\documentclass[10pt,twocolumn,letterpaper]{article}

\newcommand{\codeurl}{https://github.com/g1239/DeepSink}
\newcommand{\pageurl}{https://g1239.github.io/DeepSink/}
\newcommand{\contactemail}{wzy147@bupt.edu.cn}

\usepackage[pagenumbers]{cvpr}
\usepackage{microtype}

\renewcommand{\paragraph}[1]{\vspace{.5em}\noindent\textbf{#1.}}

\usepackage[T1]{fontenc}
\usepackage{graphicx}
\usepackage{amsmath,amssymb}
\usepackage{booktabs}
\usepackage{array}
\usepackage{xspace}
\newcommand{\src}[1]{s_{#1}}
\usepackage{colortbl}
\usepackage{tabularx}
\newcommand{\rowsep}{\arrayrulecolor{black!25}\specialrule{0.4pt}{1.5pt}{1.5pt}\arrayrulecolor{black}}

\usepackage{fontawesome5}
\definecolor{linkblue}{rgb}{0.21,0.49,0.74}
\usepackage[breaklinks,colorlinks,allcolors=linkblue]{hyperref}
\title{Anchored and Aging: A Deep Dive into What Attention Sinks Do in Next-Scale Visual Autoregression}
\author{
  Ziyang Wang\textsuperscript{1}\quad Chenxu Yao\textsuperscript{1}\quad Yu Tian\textsuperscript{2}\quad Qixi Lu\textsuperscript{1}\quad Lei Huang\textsuperscript{1}\quad Xinyi Zeng\textsuperscript{3}\\
  Xianlin Zhang\textsuperscript{1}\quad Xiang Gao\textsuperscript{1}\quad Jiahao Zhu\textsuperscript{1}\quad Xuling Zhang\textsuperscript{2}\quad Xueming Li\textsuperscript{1}\quad Yue Zhang\textsuperscript{1}\\[4pt]
  \normalsize\textsuperscript{1}\,Beijing University of Posts and Telecommunications\quad \normalsize\textsuperscript{2}\,Qihoo 360\\
  \normalsize\textsuperscript{3}\,Tsinghua University\\[5pt]
  {\small
    \href{\codeurl}{\faGithub\enspace Code}\quad
    \href{\pageurl}{\faGlobe\enspace Project page}\quad
    \href{mailto:\contactemail}{\faEnvelope\enspace\contactemail}}
}
\hypersetup{
  pdftitle={\thetitle},
  pdfauthor={Ziyang Wang, Chenxu Yao, Yu Tian, Qixi Lu, Lei Huang, Xinyi Zeng, Xianlin Zhang, Xiang Gao, Jiahao Zhu, Xuling Zhang, Xueming Li, Yue Zhang},
  pdfkeywords={visual autoregressive generation, interpretability and explainable AI, attention sink}
}
\makeatletter
\apptocmd{\@maketitle}{
  \begingroup
  \centering
  \vspace{5pt}
  \begin{minipage}{.9\textwidth}
    \centering
    \captionsetup{type=figure}
    \includegraphics[width=.98\linewidth]{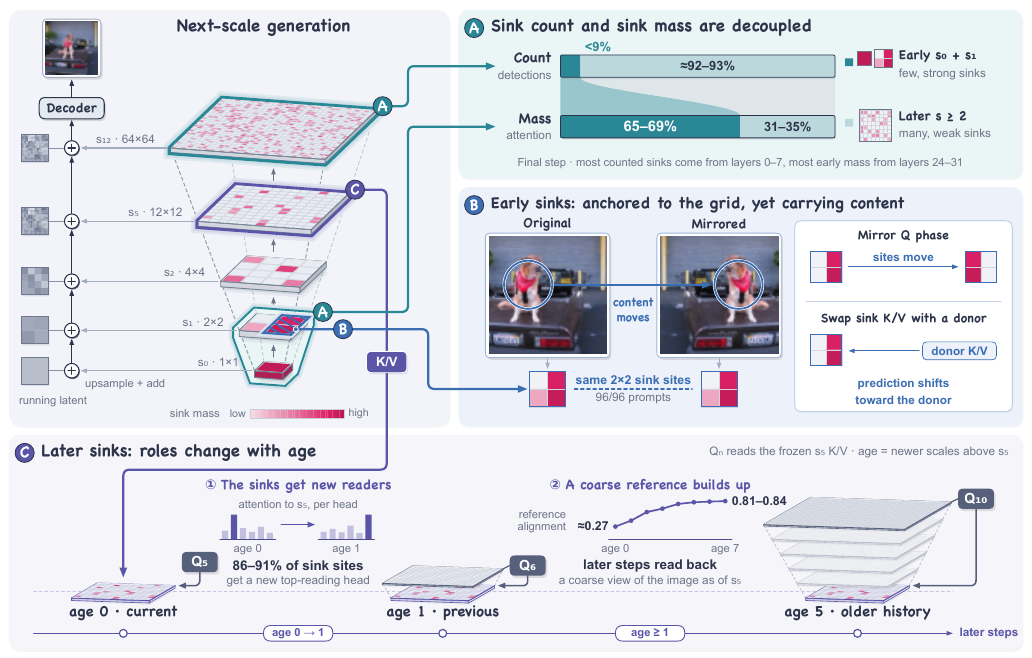}
    \caption{\textbf{Attention sinks in next-scale generation.}
      At left, each scale writes K/V once for every finer scale to read.
      \textbf{(A)}~At the final step, the newest grid leads in count and the first two scales in mass.
      \textbf{(B)}~Early sinks stay fixed when the image is mirrored and move when the query phase is mirrored, yet still carry image content.
      \textbf{(C)}~As the frozen $12{\times}12$ cache ages, its sinks build a coarse reference to existing image content.}
    \label{fig:teaser}
  \end{minipage}
  \par
  \vspace{8pt}
  \endgroup
}{}{\PackageError{arxiv}{Could not attach the page-one figure}{}}
\makeatother

\begin{document}
\maketitle
\begin{abstract}
Attention sinks are tokens that draw a disproportionate share of attention. Frontier LLMs now handle them by design after their sinks were dissected. Next-scale visual autoregression, a leading route to image generation, needs the same groundwork: the behaviors of its sinks should decide how its architectures evolve. It is also an ideal place to analyze sinks cleanly. The 1D sequence binds a token's position, write time and even content together; next-scale prediction pulls them apart, placing each scale on a 2D grid whose cells are not bound to particular image content and writing its cache once for every finer scale to reread. Yet these sinks remain undissected: existing studies record where they appear and how generation reacts when they are perturbed, and caching methods keep the earliest scales without explaining why. On the other hand, tools built for LLM sinks mislead here, as a single softmax jointly normalizes tokens across scales of vastly different sizes. We build an analysis lens that gives each of the three properties its own control. Across all 512 heads of Infinity-2B, it shows that sinks are anchored and aging. Early sinks are anchored to the model's own grid, not to what the image shows, yet they still carry image content. Later sinks are aging: as finer scales are added, each frozen cache we follow, from $4{\times}4$ to $24{\times}24$, shifts step by step from synthesizing new content to serving as a reference to what the image already contains. Sinks in next-scale models are thus not idle outlets but where the model reads back its own past, a prior that future architectures for next-scale prediction should build on.
\end{abstract}

\section{Introduction}
\label{sec:intro}

Almost every Transformer develops \emph{attention sinks}: a few keys that absorb a disproportionate share of attention regardless of what the query is looking for~\cite{xiao2024streamingllm,darcet2024registers,sun2024massive}. In large language models (LLMs) the story of the sink has largely run its course. Its origin and behavior have been dissected in depth~\cite{gu2025sink,guo2024activedormant,barbero2025first,bondarenko2023quantizable}, and frontier architectures now build the handling of the sink of vanilla softmax attention into their design. Three remedies ship in flagship open models: a learned per-head sink bias in the softmax denominator, as in gpt-oss~\cite{openai2025gptoss} and DeepSeek-V4.1~\cite{deepseekai2026deepseekv41flash,deepseekai2026flash1017}; a gate on the attention output~\cite{qiu2025gated}; and linear-attention or state-space layers with no softmax competition~\cite{yang2025gateddelta,gu2024mamba}, which Qwen3.8-Next~\cite{qwen2026design} pairs with gated attention. The same choices recur across many other recent releases~\cite{xiaomi2026mimo25inference,mimo2026v25pro,moonshot2026kimik31pro,tencent2026hy4preview,nvidia2026nemotron35,ibm2026graniteswash,recursive2026flint,fields2026fmpochi}.

Next-scale visual autoregression~\cite{tian2024var,han2025infinity} has become one of the leading routes to image generation, yet its sinks have not yet been explained. What is known is where they appear and how generation reacts when their attention or values are perturbed~\cite{li2026exploring}, and that caching methods for these models do well to keep the earliest scales~\cite{xu2026amskv,qin2026hack,li2026sparvar}. Why early scales attract attention, what the sinks carry, and whether a language model's treatment of sinks would transfer remain open. The answers decide whether a sink in a visual generator is an outlet that can be engineered away or part of how the image is built. In language models, sink-aware architecture design came only after the sink had been dissected; visual autoregression needs the same groundwork before its architecture  optimizations can follow.

Next-scale models are also an unusually good place to ask what a sink \emph{is}. In a 1D sequence the first token is at once the first position, the first key written and, typically, a fixed piece of content. Which of these properties makes it a sink is hard to test, because changing one usually changes the others. Next-scale prediction breaks this entanglement. The tokens of each scale occupy a 2D token grid, and no cell of that grid is bound to particular image content. Each scale's cache is written at a known step, before its own tokens are sampled, and every later step reads it with a new and finer query grid. Questions entangled in a language model become directly testable: \textbf{(i) Is a sink bound to its grid position or the content placed there? (ii) Does the same cache keep one role throughout generation?}

To answer them we build an \emph{analysis lens} that gives position, write time and content each its own control (\cref{sec:lens}), built only from real images and the model's own caches. Mirroring the image before the encoder moves content across a fixed grid; following one frozen cache through later steps holds what was written fixed while the reading side changes; swapping its sinks' values with another image's changes only what they carry. The first two have no counterpart in a 1D sequence. A single yardstick, the share of all visible keys, makes sinks comparable across scales whose key counts span four orders of magnitude. We apply the lens to all 512 heads of Infinity-2B~\cite{han2025infinity} and confirm the main conclusions on held-out inputs.

The lens first corrects where sinks are. Counting sinks and weighing them give opposite maps (\cref{fig:teaser}A). Counted, sinks seem to flood the newest grid; weighed, the two earliest scales hold 65--69\% of all sink mass at the final step, and the two maps are drawn by different layers: most current-scale sinks come from layers 0--7, most early-sink mass from layers 24--31. Sinks thus form two populations, a few strong early ones and many weak later ones. The few strong early sinks answer the first question (\cref{sec:early}): they follow the grid, not the content. Identical inputs told apart only by position phase (the RoPE rotation at each grid cell) create them, and rewriting the query phase moves them with no measurable change in two image-quality metrics. Anchored as they are, they are not empty: a small share of their scale's cache carries most of its image-specific effect. The many weak later sinks answer the second (\cref{sec:midlate}). As sets, they do not act as idle outlets: the computation uses the values they write, and what changes is how their cache is read. Every cached scale we follow, from $4{\times}4$ to $24{\times}24$, first serves to synthesize new content and, as finer scales are added, turns step by step into a coarse reference to what the image already contains. Up to $16{\times}16$ the source's sinks carry this reference; at $20{\times}20$ and $24{\times}24$ it flows outside them. Sinks in next-scale models are thus not idle outlets but where the model reads back its own past, and sink-aware architectures for these models need a different starting point from those of frontier LLMs. Our contributions and main insights are:
\begin{itemize}
  \item \textbf{An analysis lens for sinks in next-scale prediction} that gives a sink's position, write time and content separate controls and avoids misreadings specific to multi-scale attention. It splits sinks into a few strong early ones and many weak later ones; neither kind is an idle outlet.
  \item \textbf{Early sinks are anchored} to the grid: position phase creates and steers them, yet they still carry image content.
  \item \textbf{Later sinks are aging} across steps:
  each frozen cache from $4{\times}4$ to $24{\times}24$ shifts step by step from synthesis toward reference as it ages.
\end{itemize}

\section{Related Work}
\label{sec:related}

\paragraph{Attention sinks in language models}
Xiao~\etal~\cite{xiao2024streamingllm} named the first tokens that stabilize windowed generation attention sinks. Later work traced them to massive activations that act as biases~\cite{sun2024massive}, described them as key biases that store excess attention without contributing values~\cite{gu2025sink}, found ``value-state drains'' in dormant heads~\cite{guo2024activedormant}, and argued that sinks prevent over-mixing~\cite{barbero2025first} or let heads do nothing~\cite{bondarenko2023quantizable}. This picture of an idle outlet shaped the remedies that followed~\cite{bondarenko2023quantizable,openai2025gptoss,qiu2025gated}. Fesser~\etal~\cite{fesser2026unifying} separate adaptive no-op sinks from broadcast sinks, which write a nonzero update shared across the queries of one input. We use this distinction without placing our sinks in either class.

\paragraph{Sinks and registers in vision models}
Vision Transformers develop high-norm tokens on background patches that are repurposed for global computation, and register tokens can absorb them~\cite{darcet2024registers}. Large multimodal models have visual sinks whose removal barely affects answers~\cite{kang2025see}. These models use 2D grids but without cache.

\paragraph{Next-scale visual autoregression}
VAR~\cite{tian2024var} replaced raster next-token prediction~\cite{sun2024llamagen} with next-scale prediction, and Infinity~\cite{han2025infinity} scaled it to text-to-image generation with bitwise tokens. Its sinks have been located and perturbed, not yet explained. On Infinity, Li~\etal~\cite{li2026exploring} report that the $1{\times}1$ token is the dominant sink, how sinks change across generation stages, and that perturbing sink logits, values, heads or scales degrades images; their head controls and register experiments use other models. Caching methods keep the earliest scales: AMS-KV retains the first two~\cite{xu2026amskv}, HACK keeps them in structural heads~\cite{qin2026hack}, and SparVAR treats the first five as a dense sink~\cite{li2026sparvar}. None asks why early scales become sinks, what they carry or how a frozen cache is read as it ages.

\section{An Analysis Lens for Next-Scale Sinks}
\label{sec:lens}

The three controls of the lens share the sink criterion and the one-step readout defined below.

\paragraph{Next-scale prediction}
Infinity-2B~\cite{han2025infinity} generates 13 token maps $\src0,\dots,\src{12}$ with side lengths $1$, $2$,$\dots$, $40$, $48$ and $64$, then decodes the sum of their upsampled codes. At \emph{step} $r$ the model predicts all positions of scale $r$ in parallel. Its queries attend, in a \emph{single} softmax, to the cached keys of $\src0,\dots,\src{r-1}$ and to scale $r$ itself; at the final step this is $N{=}10{,}521$ keys. We call each scale, seen as cached keys and values, a \emph{source} $s$. Its K/V is computed from the image accumulated up to $s{-}1$, before its own tokens are sampled, and is never updated. Relative to step $r$, a source $s$ is \emph{current} ($s{=}r$), \emph{previous} ($s{=}r{-}1$) or \emph{history} ($2\le s\le r{-}2$); $\src0$ and $\src1$ are the \emph{early} sources. The step at which a source passes from one role to the next is a \emph{role boundary}, and the \emph{age} of a source is $r-s$. Queries and keys are $\ell_2$-normalized and then rotated by a 2D RoPE~\cite{su2021roformer}, whose rotation at each grid coordinate we call its \emph{position phase}. A large key norm, a common explanation of sinks in language models~\cite{sun2024massive}, therefore cannot make a sink here.

\paragraph{Sinks are defined over all visible keys}
Let $a_{ij}$ be the attention from query $i$ to key $j$ at one step, layer and head, $\mathcal{Q}$ the queries of the current scale and $N$ the number of keys visible to them. Key $j$ is a sink if
\begin{equation}
  \underbrace{\frac{1}{|\mathcal{Q}|}\sum_{i\in\mathcal{Q}} a_{ij} \;\ge\; \frac{4}{N}}_{\text{strong on average}}
  \;\text{\&}\;
  \underbrace{\frac{1}{|\mathcal{Q}|}\sum_{i\in\mathcal{Q}} \mathbf{1}\!\left[a_{ij} > \frac{2}{N}\right] \;\ge\; \frac{1}{2}}_{\text{shared by most queries}} .
  \label{eq:sink}
\end{equation}
Both thresholds are relative to the uniform share over \emph{all} visible keys, so they scale as $N$ grows across four orders of magnitude. Normalizing inside one scale instead would be badly misleading: an $8{\times}8$ scale that receives 0.076\% of all attention can still show a peak five times its internal uniform level, and on $8{\times}8$ grids the two definitions share a single sink out of 2{,}054 (\cref{app:measurement}).

\paragraph{Count and mass are separate quantities}
We report the \emph{count} $C$ of sinks and their total attention \emph{mass} $M$ (attention averaged over queries and summed over the sinks) separately. They are linked by $C \;=\; \frac{N\,M}{N\mu},$ where $\mu=M/C$ is the mean mass per sink, so $N\mu$ measures how many times stronger than uniform one sink is. They tell whether a growing count reflects more attention (rising $M$) or simply more candidates (rising $N$).

\paragraph{Mirror the image, not the tokens}
To ask whether a sink follows grid position or content, we flip each image left--right, up--down or by $180^\circ$ \emph{before} the tokenizer and encode it afresh. The content moves to mirror cells while the model's coordinates stay, and reconstruction quality is preserved (LPIPS~\cite{zhang2018lpips} $0.021$ vs.\ $0.026$), whereas permuting tokens would damage the image. For every sink we then compare two hypotheses: it stays in its cell, or it moves with the content to the mirror cell (\cref{app:measurement}).

\paragraph{Intervene on the sinks of each step}
The sinks of a source change from step to step, so we edit three objects of a source: its \emph{sink set} at a step, its keys that satisfy \cref{eq:sink} there, pooled over layers and heads; its \emph{fixed set} $F_{12}$, the sink set at step 12 held fixed at earlier steps, which separates how a cache is read from which of its keys are sinks; and the whole source. On a sink set we apply four edits:
\begin{center}
\footnotesize
\setlength{\tabcolsep}{4pt}
\begin{tabular*}{\columnwidth}{@{\extracolsep{\fill}}>{\bfseries}lll@{}}
\toprule
\mdseries Edit & Keeps & Deviation measures \\
\midrule
mean V & weights, shared write & image-specific content \\ \rowsep
zero V & weights only & all written content \\ \rowsep
delete & nothing & content and weight competition \\ \rowsep
donor V & weights, another image's V & transferable content \\
\bottomrule
\end{tabular*}
\end{center}
Mean V is the average of the same position over other images (\cref{app:stats}); it keeps the sinks' \emph{shared write}, the part of their values common to all images. A no-op sink would be unaffected by zero V. The shared-V recovery
\begin{equation}
  R \;=\; 1-\frac{\lVert Z_{\text{mean}}-Z_{\text{native}}\rVert}{\lVert Z_{\text{zero}}-Z_{\text{native}}\rVert}
  \label{eq:recovery}
\end{equation}
is 1 when a cross-image mean V fully replaces the native one and 0 when it is as harmful as zero V. For donor-V swaps we measure the cosine of the output change with two directions: the donor's \emph{new content} at this step, and the \emph{source's earlier content}, the difference between the two images' accumulated content when the source was written, that is, what the image already contains. We call the two cosines the new-content alignment and the \emph{reference alignment}; the two directions are uncorrelated ($|\rho|\le0.01$).

\paragraph{Read out one step, aligned by age}
Because all scales are summed into one latent, editing a mid-generation sink barely alters the final outline, and free continuation mixes in trajectory divergence. We therefore fix the prefix with teacher forcing and read out only the intervened step: the NLL of its true residual target and its expected update under Infinity's bitwise quantizer, which predicts each token as a vector of binary bits, and compare sources at equal age.

\paragraph{Data and statistics}
All distributional results use all 32 layers $\times$ 16 heads. Effects are found on a discovery set of 80 inputs and confirmed on two held-out sets: COCO-96~\cite{lin2014coco}, 96 unused val2017 images whose history comes from encoding the real image under the shared caption ``A photograph.'', and Parti-96~\cite{yu2022parti}, one prompt from each of 96 unused series with model-generated history. Intervals are 95\%: $t$ intervals clustered by shared donor for donor-V results, bootstraps over inputs or scenes elsewhere (\cref{app:stats}). Individual sink sites differed between GPU types in pilot runs, so we repeated the conclusions most sensitive to the layout of sinks on two GPU types; all hold (\cref{app:hardware}).

\section{Where Are the Sinks? Count and Mass Part Ways}
\label{sec:where}

\begin{figure*}[t]
  \centering
  \includegraphics[width=0.9\linewidth]{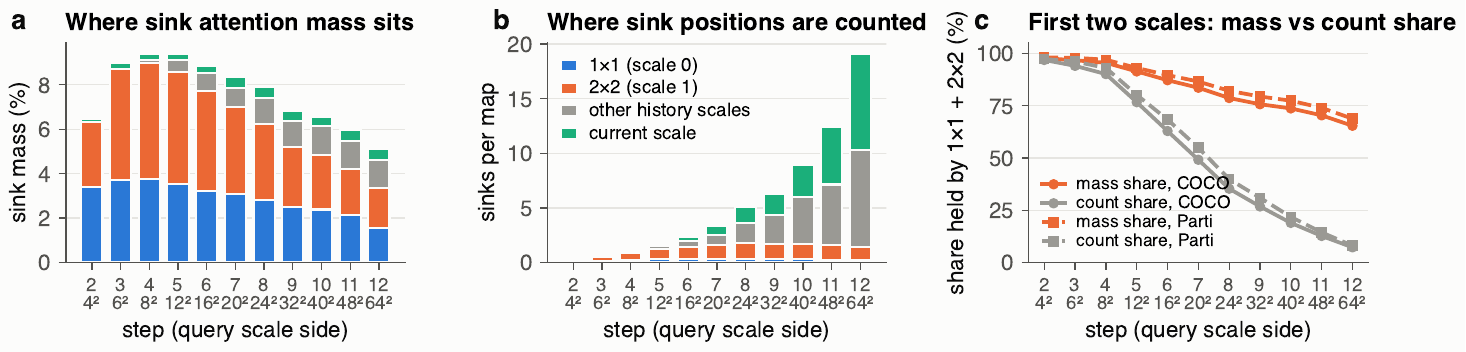}
  \caption{\textbf{Counting sinks and weighing them give opposite maps.}
  \textbf{(a)} Total attention mass of all sinks at each step, split by the scale the sinks belong to (COCO-96; Parti-96 is nearly identical).
  \textbf{(b)} The same split by number of sinks.
  \textbf{(c)} Share of the first two scales in sink mass and in sink count. From step 2 to step 12 the early share of mass falls only from 98\% to 65--69\%, while its share of the count falls from 97\% to 7--8\%.}
  \label{fig:countmass}
\end{figure*}

Where the sinks are depends on whether one counts them or weighs them (\cref{fig:countmass}). By mass, the two earliest scales dominate throughout: $\src0$ and $\src1$ hold 98\% of all sink mass at step 2 and still 65\% (COCO) and 69\% (Parti) at step 12; with mean thresholds from $3/N$ to $8/N$, or a 75\% query coverage, this share stays between 60\% and 77\%. By count, the picture reverses. From steps 9--10 on the most numerous sinks sit on the newest scale, and at step 12 the $64{\times}64$ grid holds 46\% of all sinks but only 10\%, and the early share of the count drops to 7--8\%. Both datasets and both CFG branches~\cite{ho2022cfg} agree.

\paragraph{More sinks, not stronger sinks}
For the current scale between steps 8 and 12, the number of visible keys grows $7.03\times$ and the sink count $6.29\times$, while the sink mass stays constant ($1.00\times$) and one sink's strength rises only from $5.6$ to $6.2$ times uniform: later sinks are many and individually weak. A single early sink at step 12 weighs 2.41\% of the attention, 41 (COCO) to 47 (Parti) times a current-scale sink.

\paragraph{Two populations}
The two maps are drawn by different layers. At step 12, 60--62\% of current-scale sinks come from layers 0--7, while 67--68\% of the early-sink mass comes from layers 24--31. Ranking positions by how often they are sinks~\cite{li2026exploring} thus measures grid size as much as attention. The strong early sinks (\cref{sec:early}) and the many weak later ones (\cref{sec:midlate}) are different objects with different mechanisms, and we treat them separately.

\section{Early Sinks: Anchored to the Grid, Carrying Content}
\label{sec:early}

\subsection{Sinks stay when the image is mirrored}
\label{sec:flip}

\begin{figure*}[t]
  \centering
  \includegraphics[width=0.9\textwidth]{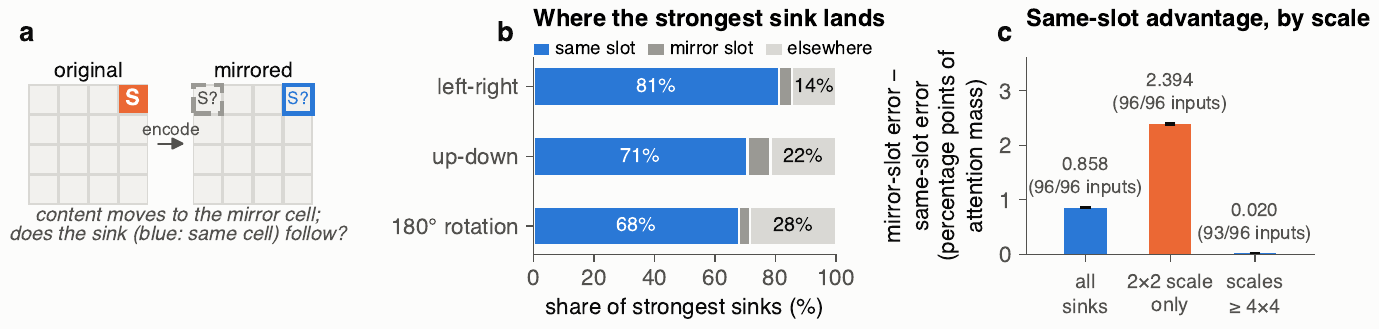}
  \caption{\textbf{Early sinks follow the grid, not the content.}
  \textbf{(a)} Mirroring before the encoder moves the content, not the model's coordinates.
  \textbf{(b)} Where the strongest sink of each source scale lands after the flip (64 held-out Parti prompts).
  \textbf{(c)} Advantage of the same-cell hypothesis over the mirror-cell hypothesis in predicting each sink's attention mass after a left--right flip (96 further Parti prompts). The $2{\times}2$ scale carries 98.7\% of the advantage.}
  \label{fig:flip}
\end{figure*}

Mirroring an image moves its content; it does not move the early sinks (\cref{fig:flip}). On 96 held-out prompts, the attention mass of each sink after a left--right flip is predicted ten times better by its original cell (error $0.0007$) than by its mirror cell ($0.0093$), on 96/96 prompts. Up--down flips and $180^\circ$ rotations agree on the $2{\times}2$ scale for 96/96 prompts. Of the strongest sinks per scale, 68--81\% land in the same cell and only 4--8\% in the mirror cell (\cref{app:early}).

Nearly all of the effect lives in the $2{\times}2$ scale (98.7\% of the same-cell advantage); from $4{\times}4$ on, later sinks move with the current input (\cref{sec:readers}). Nor are early sinks a visual ``first token'': the most frequent sinks are the right column of the $2{\times}2$ grid, not the $1{\times}1$ token, and each head's anchor is stable across images (\cref{app:early}).

\subsection{Identical inputs, read by position}
\label{sec:formation}

\begin{figure*}[t]
  \centering
  \begin{minipage}[c]{0.88\textwidth}
    \includegraphics[width=\linewidth]{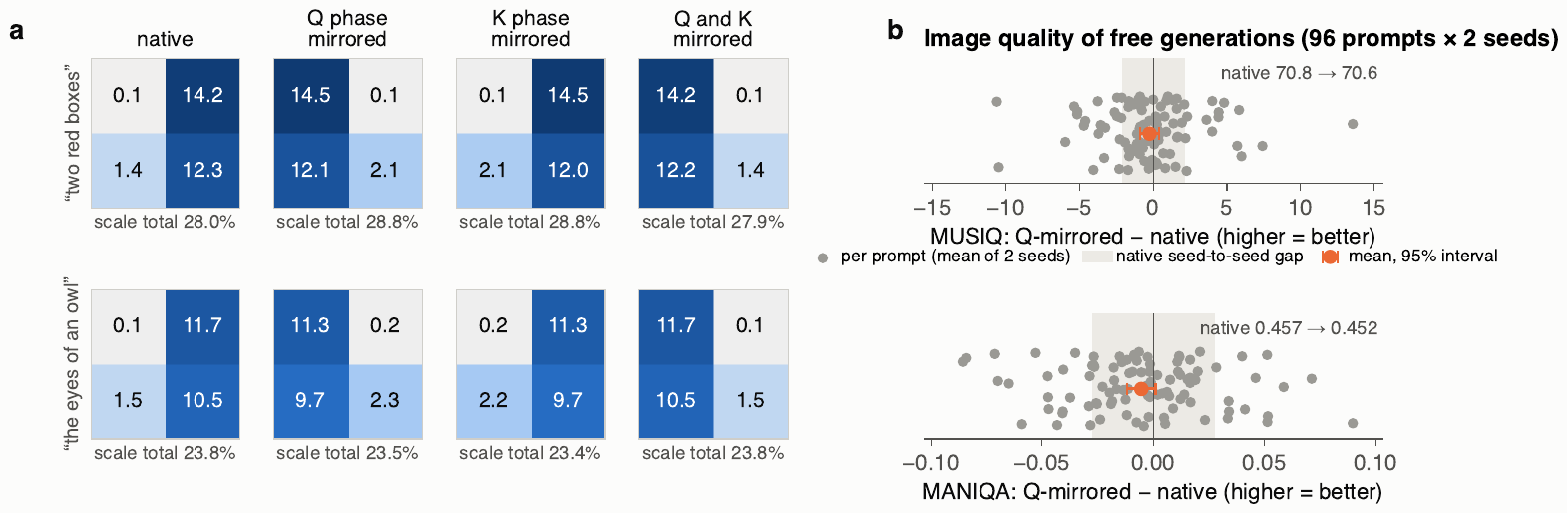}
  \end{minipage}\hfill
  \begin{minipage}[c]{0.07\textwidth}
    \centering\sffamily\scriptsize
    native\\[1pt]
    \includegraphics[width=\linewidth,trim=0bp 4bp 768bp 32bp,clip]{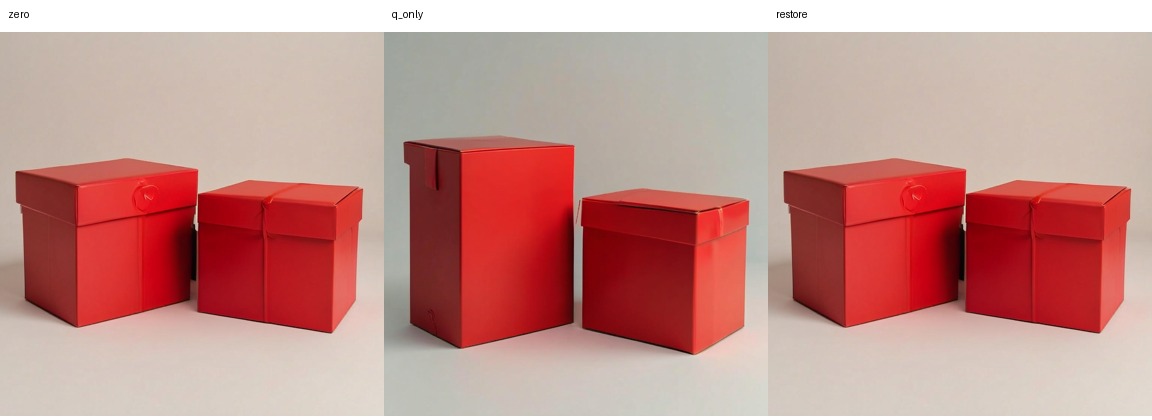}\\[1pt]
    Q-mirrored\\[1pt]
    \includegraphics[width=\linewidth,trim=384bp 4bp 384bp 32bp,clip]{figs/qphase-gen.jpg}\\[1pt]
    restored\\[1pt]
    \includegraphics[width=\linewidth,trim=768bp 4bp 0bp 32bp,clip]{figs/qphase-gen.jpg}
  \end{minipage}
  \caption{\textbf{Steering early sinks through the query phase.}
  \textbf{(a)} Attention mass (\% of all visible keys) of the four $2{\times}2$ cells at step 4 for layer 27, head 4, for two prompts. Mirroring the horizontal RoPE phase of the queries while the $2{\times}2$ scale is computed (layers 0--27, all heads) moves the sink from the right column to the left.
  \textbf{(b)} Quality change of free generations, 96 new prompts $\times$2 seeds; the shaded band is native seed-to-seed gap.
  \textbf{Right:} ``two red boxes'': native, Q-mirrored and restored; the steered image changes the layout of the left box.}
  \label{fig:qphase}
\end{figure*}

The $2{\times}2$ scale admits an exact account of where its sinks come from. Its four inputs are identical at birth: each is the upsampled $1{\times}1$ code, so before the position phase is applied the four cells share the same query, key and value. In the first layer the attention output of cell $i$ is therefore exactly
\begin{equation}
  o_i \;=\; V_1 + \alpha_i\,(V_0 - V_1),
  \label{eq:mix}
\end{equation}
where $V_1$ is the shared value of the four cells, $V_0$ the value of the $1{\times}1$ cache, and $\alpha_i$ the share cell $i$ gives to that cache (error $7\times10^{-4}$, bf16 precision). The four cells differ \emph{only} through $\alpha_i$, and $\alpha_i$ depends only on cell $i$'s position phase. Spatial structure is thus created from nothing but position, and later layers amplify it (\cref{app:early}).

\paragraph{Steering the query phase moves the sinks}
If position phase creates the sink, rewriting it should move the sink. While the $2{\times}2$ scale is computed we replace the horizontal RoPE phase of every query with its mirror and change nothing else. The sink moves from the right column to the left (\cref{fig:qphase}a). On 96 new prompts with two seeds each, the sink peak moves to the mirrored cell in 192/192 generations. Two no-reference quality metrics detect no mean change: MUSIQ~\cite{ke2021musiq} $-0.25$ $[-0.90, 0.40]$ and MANIQA~\cite{yang2022maniqa} $-0.005$ $[-0.012, 0.001]$, both inside the native seed-to-seed gap (\cref{fig:qphase}b). Individual images can change composition (\cref{fig:qphase}, right). The attraction is shared across images: it survives seed changes and a cross-image mean key, and later layers rebuild it when the first layer's spatial differences are erased (\cref{app:early}).

\subsection{Anchored, yet carrying content}
\label{sec:earlycontent}

\begin{figure*}[t]
  \centering
  \includegraphics[width=0.9\textwidth]{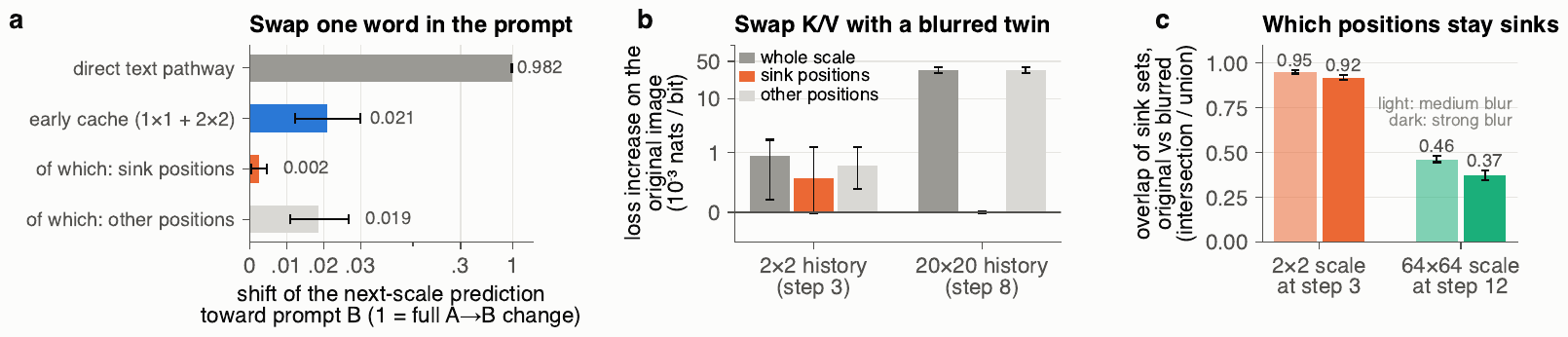}
  \caption{\textbf{Position-anchored sinks still carry content.}
  \textbf{(a)} 24 prompt pairs that differ in one word; image codes are held fixed and only the text condition changes. The shift of the step-2 prediction toward prompt B is split by pathway (1 = the full A$\to$B change).
  \textbf{(b)} Loss change when only the cached K/V of the named scale is replaced by that of a background-blurred twin (96 COCO scenes).
  \textbf{(c)} Overlap of the sink sets of original and blurred images (24 scenes): the $2{\times}2$ sinks barely change, the $64{\times}64$ sinks are reshuffled.}
  \label{fig:earlycontent}
\end{figure*}

A fixed position does not mean an idle sink. We replace the cached K/V of an early source with that of a donor that differs in one controlled way and measure how far the next prediction moves toward the donor's.

\paragraph{Image content}
The donor is the same scene with its background blurred outside a depth-guided focus band, so the foreground pixels are untouched. On 96 new scenes, swapping only the sink set of the $2{\times}2$ history at step 3 moves the prediction toward the donor, and the values carry this effect: swapping them alone reproduces it in full, whereas swapping the keys alone moves the prediction less than 5\% as far (\cref{app:early}). The sink set occupies 9.2\% of the scale's layer--head--position slots and holds 53\% of its attention; its values carry 60.2\% $[58.0, 62.6]$ of the scale's transferable effect (Shapley share~\cite{shapley1953value}). This share exceeds their 58.0\% share of the direct write: at an equal write, the sinks move the prediction further than the rest of the scale. The anchor stays put while the content flows: after blurring, the $2{\times}2$ sink set is nearly unchanged (Jaccard $0.95$/$0.92$), whereas the $64{\times}64$ set is reshuffled ($0.46$/$0.37$, \cref{fig:earlycontent}c).

\paragraph{Text content}
For prompt pairs differing in one attribute word, the early cache carries a small part of the change alongside the direct text pathway: $2.1\%$ of the full A$\to$B shift, of which the sink set accounts for $0.24\%$ (\cref{fig:earlycontent}a).

\paragraph{Why it matters}
Unlike the no-op sinks of language models, early sinks in next-scale models are a concentrated channel. The model's own coordinates fix where they sit, through a mechanism simple enough to write down and steer, and from these known cells a tenth of the slots writes three-fifths of the scale's transferable content.

\section{Later Sinks: From Synthesis to Reference}
\label{sec:midlate}

From $4{\times}4$ on, sinks make up 92--93\% of all sinks at the final step but only about a third of their mass. We ask what these many weak sinks are, who reads them, and what for. Sources $\src0$, $\src1$ stay in every native computation but are excluded from the objects and denominators here.

\subsection{Not no-op sinks}
\label{sec:notnop}

\begin{figure}[t]
  \centering
  \includegraphics[width=0.85\columnwidth]{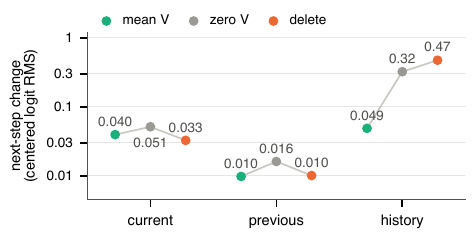}
  \caption{\textbf{Removing what later sinks write changes the prediction.} All sink sets of one role are edited together at steps 5--10; points are input medians averaged over COCO-96 and Parti-96. Each edit is measured against an unedited replay through the same attention path. For history, zero V moves the prediction more than mean V, and deleting moves it further, on 192/192 inputs.}
  \label{fig:notnop}
\end{figure}

The no-op account of language-model sinks~\cite{gu2025sink,guo2024activedormant,bondarenko2023quantizable} describes a sink with a small value that takes enough weight to dampen other updates and can lose its value without consequence. The decisive test is the last one.

\paragraph{Normal values, little weight}
Of all 2{,}885{,}201 later sink positions of 192 inputs, not one has a value norm below a third of the other tokens of its layer, head and source; the median ratio is $1.00$. A sink of weight $w$ scales every other key by $1-w$; for 97.5\% of later sinks $w<1\%$, against 2.41\% for one early sink at step 12. They are many small shares, not one large share that absorbs updates.

\paragraph{Removing what they write changes the prediction}
For history sink sets, zero V moves the next-step prediction 6--7 times as far as mean V (median $0.29$/$0.35$ vs.\ $0.047$/$0.050$ for COCO/Parti) on 192/192 inputs, and deleting the keys moves it further still on 192/192 (\cref{fig:notnop}); in free generation the deletion visibly reshapes objects (\cref{app:gallery}). Current-scale sink sets also respond more to zero V than to mean V. These sinks thus carry a shared write the computation uses, and they also compete for weight: later sinks matter collectively, through what they write in common.

\subsection{Readers change at the role boundary}
\label{sec:readers}

\begin{figure*}[t]
  \centering
  \includegraphics[width=\textwidth]{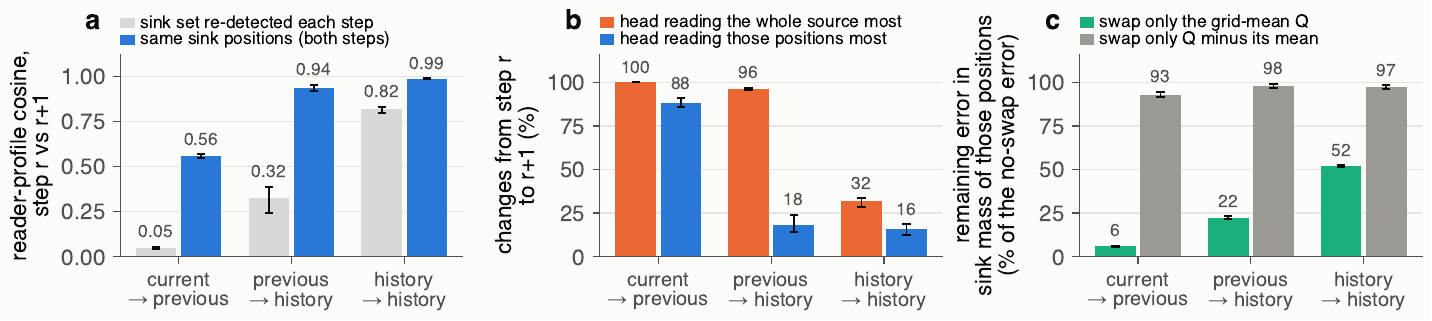}
  \caption{\textbf{The heads reading a frozen cache are replaced when it stops being current.} Adjacent steps of the same source, grouped by its role at the earlier step; 192 inputs.
  \textbf{(a)} Similarity of head reading profiles between steps $r \& r{+}1$: grey, sink sets re-detected at each step; blue, the same sink positions at both steps (union of the two sets).
  \textbf{(b)} How often the most-reading head changes.
  \textbf{(c)} Step-$r$ queries read inside the true key set of step $r{+}1$, with one part replaced by that of step $r{+}1$, e.g.\ $Q_r-\bar Q_r+\bar Q_{r+1}$ for the grid mean: remaining error in the sink mass of those positions against native step $r{+}1$, as a share of the error with no part replaced. The grid-mean query alone explains 94\% of the first switch, and 93.7\% when each swapped query keeps its native norm. Bars span the two datasets and two CFG branches.}
  \label{fig:readers}
\end{figure*}

The heads that read a source change with its role (\cref{fig:readers}). When a source moves from current to previous, its most-reading head changes in 100\% of cases, and on the very same sink positions in 86--91\%. One step later, from previous to history, the readers of the same positions are largely retained (14--24\% change) while the positions selected inside the source shift. Once in history, both are stable.

The switch is carried by the grid-mean query, which alone reproduces 94\% of it, while the residual of each position explains almost none (\cref{fig:readers}c). Where a source sits also follows its role. Shifting the current input by one cell, the attention maps of 66--73\% of current sink sets move with it, while history sink sets stay put for 84\% of their mass.

\subsection{A frozen cache changes role as it ages}
\label{sec:aging}
\begin{figure*}[t]
  \centering
  \includegraphics[width=0.9\textwidth]{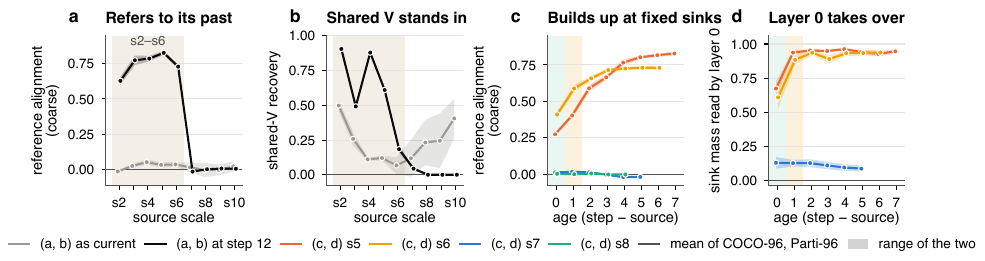}
  \caption{\textbf{One frozen cache is read differently as it ages.}
  Lines: mean of COCO-96 and Parti-96; bands: range of the two.
  \textbf{(a, b)} The sink set of the same source $s$, re-detected at each step, as the current scale (grey) and as history at step 12 (black).
  (a) Coarse reference alignment (DC removed, up to 2 cycles per image). (b) Shared-V recovery $R$ (\cref{eq:recovery}).
  For $\src2$--$\src6$ (shaded) both readouts rise in every source and both datasets; the sink sets of $\src7$--$\src{10}$ show neither, and for $\src7$ and $\src8$ the reference lies outside them (\cref{tab:fixedsets}).
  \textbf{(c, d)} Fixed sets $F_{12}$ of sources $\src5$--$\src8$ aligned by age (green band: current; yellow: previous); means over inputs. (c) Coarse reference alignment; (d) the share of the fixed set's mass read by layer 0 ($\src8$ has none).
  At fixed positions the reference of $\src5$ and $\src6$ rises from age 1; that of $\src7$ and $\src8$ stays at zero at every age.}
  \label{fig:aging}
\end{figure*}

Because a source's cache stays fixed after it is written, any change between two of its steps lies in how it is read. We ask what the new readers of \cref{sec:readers} do with it, following every source from the step where it is the current scale to step 12, where it is old history, and edit three objects (\cref{sec:lens}): its re-detected sink set, with all four edits (7296 source--step cells in total), and, for $\src2$--$\src8$, its fixed set $F_{12}$ and the whole source, with the donor-V swap.

\paragraph{Whole caches turn from synthesis to reference}
Edited as a whole, every source from $\src2$ to $\src8$ follows the same course. Its new-content alignment falls from $0.62$--$0.73$ at birth to $0.03$--$0.29$ at step 12, and its coarse reference alignment reaches $0.69$--$0.98$ (\cref{tab:fixedsets}). The coarse alignment drops the image-wide mean (DC) and keeps spatial frequencies up to 2 cycles per image.

\paragraph{Up to $16{\times}16$, the sinks carry the reference}
Where the reference sits depends on scale. As the current scale, the sink sets of $\src2$--$\src6$ ignore this direction. At step 12 the sink sets of the same sources follow it closely: their coarse reference alignment climbs from near zero to $0.60$--$0.84$ (\cref{fig:aging}a), and the alignment over all frequencies rises on every one of the 192 inputs. It is specific to what this image already contains: it lies at or above the 99.7th percentile of 200 phase-randomized directions, while a mismatched donor or a spatially permuted direction gives alignments within $0.04$ of zero. At an equal direct write, the sinks of $\src5$ carry more of it than the rest of the source at steps 10 and 12 (\cref{app:fixedsets}). What these sinks hand forward is coarse (\cref{app:bands}), which is what a finer scale needs to stay coherent with the layout already generated. For $\src7$ ($20{\times}20$) and $\src8$ the reference flows outside the sinks: their fixed sets stay within $0.03$ of zero at every age, at the level of phase-randomized directions (\cref{fig:aging}c), matching what fine grids show for image content (\cref{app:carriers}).

\paragraph{The reference builds up step by step}
On fixed positions the reference grows from the first step after a source stops being current (\cref{fig:aging}c). For $\src5$ the coarse reference alignment of $F_{12}$ is $0.42$/$0.39$ (COCO/Parti) at age 1, $0.68$/$0.65$ at age 3 and $0.84$/$0.81$ at step 12; $\src3$, $\src4$ and $\src6$ follow the same course, and $\src2$ rises later and more slowly (\cref{tab:fixedsets}). Layer 0 takes over the reading of $\src4$--$\src6$ as they leave the current scale, its share of the fixed set's mass rising from 51--73\% to 85--99\% (\cref{fig:aging}d).

\paragraph{Part of the role becomes a shared write}
How much of a sink set's effect can a cross-image mean V supply? For aged $\src2$--$\src6$ far more than when they were current; for $\src4$ the recovery $R$ rises from $0.10$ to $0.90$ (\cref{fig:aging}b). This shared write acts in all frequency bands, fine detail included (\cref{app:bands}), and the donor-V swap still moves fine-scale content: aged coarse sources turn toward reference without ceasing to synthesize.

\paragraph{What this means}
In a language model a key's role is fixed by its slot in one sequence. In next-scale generation the same frozen K/V is read differently depending on how many finer scales sit on top of it: every cached scale we followed, from $4{\times}4$ to $24{\times}24$, turns from synthesis toward reference. Sources up to $16{\times}16$, written while the layout is still being decided, concentrate this reference in their sinks; at $20{\times}20$ and $24{\times}24$ it spreads over positions that never pass \cref{eq:sink}. Read through their sinks, the coarse caches are where a next-scale model reads back its own past.

\section{Discussion}
\label{sec:discussion}

\begin{table}[t]
  \centering
  \small
  \setlength{\tabcolsep}{4pt}
  \renewcommand{\arraystretch}{1.05}
  \begin{tabularx}{\columnwidth}{@{}>{\bfseries}l>{\raggedright\arraybackslash\hsize=0.8\hsize}X>{\raggedright\arraybackslash\hsize=1.2\hsize}X@{}}
  \toprule
  \mdseries & \textit{Adaptive no-op account} & \textit{Next-scale (this work)} \\
  \midrule
  Where & first tokens & few strong early sinks on the grid; many weak later ones \\ \rowsep
  Why there & massive activations, large key norm & position phase on identical inputs (\cref{eq:mix}); norms fixed by $\ell_2$ \\ \rowsep
  Value & small; removable without consequence & normal norms; content and a shared write \\ \rowsep
  Over time & role tied to the slot & one frozen cache, read differently as it ages \\
  \bottomrule
  \end{tabularx}
  \caption{\textbf{How next-scale sinks differ} from the adaptive no-op account of language-model sinks~\cite{xiao2024streamingllm,gu2025sink,guo2024activedormant,sun2024massive}.}
  \label{tab:compare}
\end{table}

\paragraph{Sinks are channels, not outlets}
Learned sink biases~\cite{openai2025gptoss} and output gates~\cite{qiu2025gated} give each head a zero-value option or a per-head scale for attention it does not want to spend. In trained next-scale models, the sinks such mechanisms would compete with are not idle (\cref{tab:compare}): early sinks carry the current image, later sink sets write values the computation relies on, and aged coarse sources become the reference later scales consult. This also explains why caching methods for next-scale models must keep early scales~\cite{xu2026amskv,qin2026hack,li2026sparvar}: these scales hold most of the sink mass and carry content, and with the next coarse scales they supply the reference that later scales read back. Replacing them with an idle outlet would remove an information channel. Matched-training controls agree (\cref{app:toy}): a raster next-token model trained on identical exposures puts 1.8\% of its sink mass on its earliest visual keys, against 58\% for a next-scale model, and loses nothing when their values are zeroed. In the tiny next-scale model, a learned sink bias takes only 0.14\% of the attention and lowers the early keys' share of sink mass by only 11 points, to 48\%.

\paragraph{Beyond next-scale prediction}
Native multimodal autoregressive models interleave text, images and video in one context, mixing grids of different resolutions and dimensions~\cite{wang2024emu3}. Our lens applies there, and whether a cache's role changes with its age becomes a central question.

\section{Conclusion}
\label{sec:conclusion}

Next-scale prediction separates what a 1D sequence binds together: where a key sits, when it was written and what it holds. Through this separation, attention sinks in visual autoregression appear in two kinds. Early sinks are anchored to the model's own grid, by a mechanism simple enough to steer, yet carry image content. Later sinks are many weak tokens whose caches shift step by step, with age, from synthesizing new content toward referencing what the image already contains, a reference that the sinks of coarse scales carry. These sinks are where a next-scale model reads back its own past, a prior for architecture design that differs from the one language models provide. 

{\small\bibliographystyle{ieeenat_fullname}\bibliography{references}}
\clearpage
\appendix
\renewcommand{\thesection}{\Alph{section}}
\setcounter{section}{0}
\twocolumn[{\pdfbookmark[0]{Appendix}{appendix}\centering\Large\bfseries Appendix\vspace{1.2em}}]

\section*{Guide to the Appendix}

\begin{table}[h]
  \centering
  \small
  \begin{tabularx}{\columnwidth}{@{}>{\raggedright\arraybackslash}Xl@{}}
  \toprule
  Claim in the main text & Appendix \\
  \midrule
  Sinks are defined over all visible keys; counts depend on thresholds, mass does not (\cref{sec:lens,sec:where}) & \ref{app:measurement}, \ref{app:thresholds} \\ \addlinespace[2pt]
  Early sinks follow the grid and carry image content (\cref{sec:early}) & \ref{app:early}, \ref{app:carriers} \\ \addlinespace[2pt]
  Later sink sets write values the computation uses (\cref{sec:notnop}) & \ref{app:thresholds}, \ref{app:gallery} \\ \addlinespace[2pt]
  Every cache turns from synthesis to reference; up to $16{\times}16$ the sinks carry it (\cref{sec:aging}) & \ref{app:fixedsets}, \ref{app:equalwrite}, \ref{app:layers}, \ref{app:refsize} \\ \addlinespace[2pt]
  The reference builds up step by step at fixed positions (\cref{sec:aging}) & \ref{app:fixedsets} \\ \addlinespace[2pt]
  The reference reaches the generated image & \ref{app:freegen} \\ \addlinespace[2pt]
  The role change is not driven by the scale embedding & \ref{app:scaleembed} \\ \addlinespace[2pt]
  The findings hold beyond Infinity-2B & \ref{app:crossmodel}, \ref{app:toy} \\ \addlinespace[2pt]
  A sink bias or registers do not make the early sinks idle (\cref{sec:discussion}) & \ref{app:toy} \\ \addlinespace[2pt]
  Inputs, definitions and statistics & \ref{app:stats}, \ref{app:hardware} \\
  \bottomrule
  \end{tabularx}
\end{table}

\section{Measurement Rules}
\label{app:measurement}

\begin{figure*}[t]
  \centering
  \includegraphics[width=\textwidth]{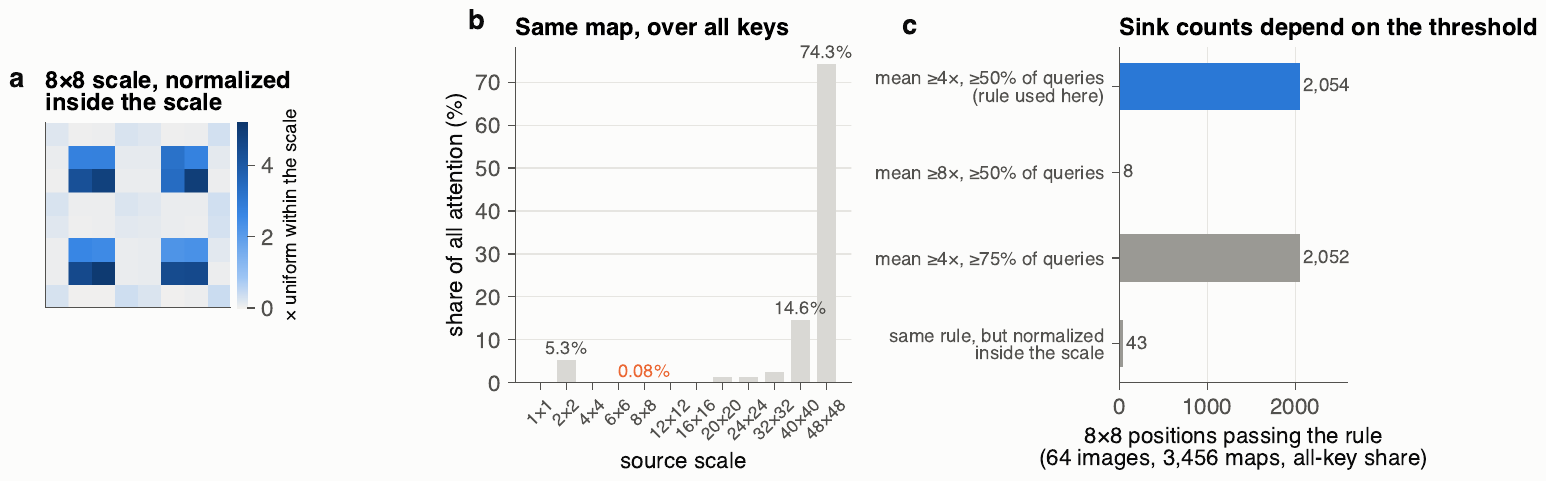}
  \caption{\textbf{Why sinks must be defined over all visible keys.} \textbf{(a, b)} One attention map of Infinity-2B (step 11, layer 31, head 2; 2{,}304 queries $\times$ 6{,}425 keys). Normalized inside the $8{\times}8$ scale, one cell reaches $\approx5\times$ uniform; over all keys the whole scale receives 0.076\% of the attention. \textbf{(c)} Number of $8{\times}8$ positions passing different rules (64 images, 3{,}456 maps).}
  \label{fig:measurement}
\end{figure*}

\begin{figure*}[t]
  \centering
  \includegraphics[width=\textwidth]{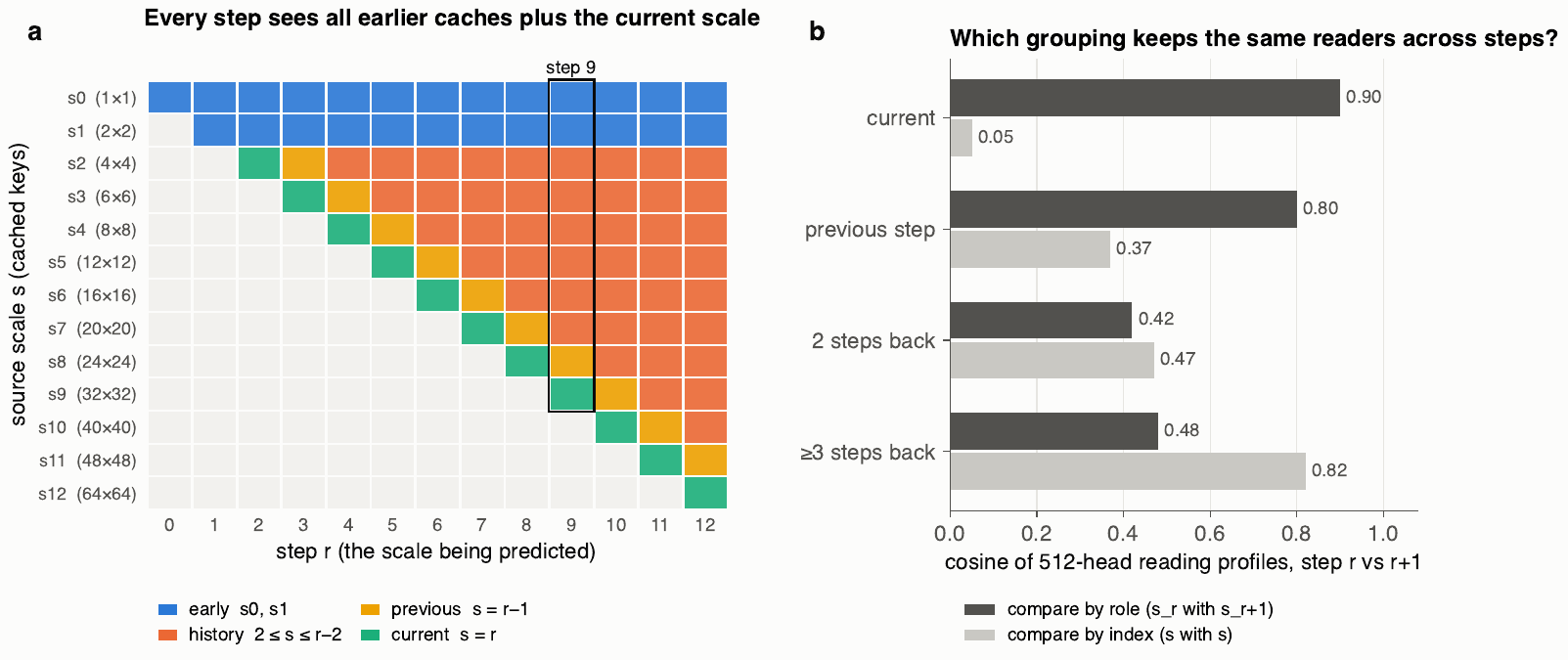}
  \caption{\textbf{Sources and roles.} \textbf{(a)} Every step sees all earlier caches plus the current scale; a source keeps its index but changes role as $r$ grows. \textbf{(b)} Cosine of 512-head reading profiles between adjacent steps (COCO discovery set, steps 4--12). Recent sources keep their readers when compared by role, sources $\ge3$ steps old when compared by index, so both coordinates are kept.}
  \label{fig:rolemap}
\end{figure*}

\paragraph{Scale-internal normalization} A scale-internal heat map can show a peak where almost no attention goes (\cref{fig:measurement}a, b). In a single-head audit, all 234 positions that pass the scale-internal rule fail the global one; their scale receives a median 0.067\% of all attention.

\paragraph{Thresholds} Raising the mean threshold from $4/N$ to $8/N$ reduces the $8{\times}8$ count from 2{,}054 to 8, while raising the query-coverage threshold from 50\% to 75\% leaves 2{,}052 (\cref{fig:measurement}c). Counts are therefore descriptive; all arguments rest on mass and interventions. Denominators include inputs and steps without sinks.

\paragraph{Head coverage} On the same 16 images, switching between six-head subsets moves the $1{\times}1$ vs.\ $2{\times}2$ difference in sink frequency by 26 points, against 0.5 points for changing how image histories are constructed. All distributional claims therefore use all 512 heads.

\paragraph{Flip probe} In \cref{fig:flip}b, same-cell and mirror-cell tolerances are set in grid-normalized distance. We exclude self-mirroring cells and keep sinks that vanish after the flip in the denominator. The mass-error comparison in \cref{fig:flip}c retains self-mirroring cells, which contribute the same error under both hypotheses.

\paragraph{Frequency bands} Output changes are decomposed into DC and bands of $(0,1]$, $(1,2]$, $(2,4]$, $(4,8]$, $(8,16]$, $(16,32]$ and ${>}32$ cycles per image. We compare only bands the source grid can express and report DC separately to keep global tone shifts from dominating similarity.

\section{Frequency Content of the Aged-Source Effects}
\label{app:bands}
On the 80 discovery inputs, 68--97\% of the reference projection of aged $\src2$--$\src6$ sinks (the projection of the donor-V swap change onto the source's earlier content) lies in the DC term and nearly all of the rest within two cycles per image. The spatial correlation length of the donor-V swap change of $\src5$, the distance at which its spatial similarity drops to 0.5, grows from 4.5 to 11.7 cells of the $64{\times}64$ grid on COCO and from 4.6 to 7.3 on Parti. In contrast, the shared write (mean V vs.\ zero V) has a non-DC median frequency of 25--28 cycles per image, and mean V partially restores the native output in all eight bands ($0.38$--$0.64$ for $\src5$). Above 16 cycles per image, the aged $\src5$ donor-V swap gives new-content alignment of $0.072$/$0.077$ (COCO/Parti).

\section{Further Evidence on Early Sinks}
\label{app:early}

\paragraph{Positions within the first two scales} Across all 512 heads and both datasets, the right column of the $2{\times}2$ grid is the most frequent sink (top-right 34.8\%, bottom-right 35.8\%), the top-left cell the least (20.5\%), and the bottom-left close to the $1{\times}1$ token. On average the four $2{\times}2$ cells exceed $1{\times}1$ by only 1.14 points, and the sign flips across steps: $1{\times}1$ leads by 7--8 points early, $2{\times}2$ by 4--7 points from step 8 on. Frequency and weight must be separated: the $1{\times}1$ token is a sink no more often than the right column, but each occurrence absorbs 2--7 times as much attention (3.2\% vs.\ 0.5--1.4\%). The anchor is a stable property of each head: freezing every head's preferred position on 16 images predicts the $2{\times}2$ peak on 64 new images 86\% of the time.

\paragraph{The attraction is shared across images}
If position phase rather than image content sets the attraction, three predictions follow, and all hold. Changing the seed changes the $2{\times}2$ values, yet the strongest cell stays in 93\% of cases. Replacing every key with the mean key of 16 other images keeps the peak in place on 32/32 new images, with the within-scale attention shape changing by 0.3\%. And erasing the first layer's spatial differences does not erase the sink: later layers rebuild it (7/8 and 8/8 images at two test sites). Position-dependent reading regenerates the same structure layer after layer.

\paragraph{Sinks at both a cell and its mirror} A sink found at both a cell and its mirror after the flip is almost never one that moved with the content. In 98\% of such cases both cells were already sinks before the flip, their masses change by a median of 2.4\%, and in 87\% of cases the stronger cell before the flip stays stronger afterward.

\paragraph{Size of the image-content effect} On the 96 background-blurred COCO scenes of \cref{sec:earlycontent}, swapping keys and values of the $2{\times}2$ sink set at step 3 moves the prediction toward the donor by $9.3{\times}10^{-3}$ $[6.6, 12.2]{\times}10^{-3}$. Swapping the values alone gives the same $9.3{\times}10^{-3}$ and the keys alone $0.4{\times}10^{-3}$; the two routes add up. The Shapley share of the sink set (\cref{app:stats}), computed on donor pairs where the scale's cache differs, is 59.9\% for the joint swap and 60.2\% for the values alone.

\paragraph{Text attribute pairs} For the 24 prompt pairs of \cref{sec:earlycontent}, the Shapley share of the sink set in the $2.1\%$ shift carried by the early cache is $0.24\%$ $[0.03\%, 0.46\%]$ of the full shift.

\paragraph{Sink share and write size} Sinks produce 58.0\% of the scale's direct write, against 53.3\% of its attention. When the larger of the two value changes is shrunk until the sink set and the rest of the scale write equally, the sinks still move the prediction further, by $2.8{\times}10^{-3}$ $[0.6, 5.4]{\times}10^{-3}$ (74 scenes; direct write as defined in \cref{app:stats}).

\section{Sink Labels and Content Carriers on Fine Grids}
\label{app:carriers}

\begin{figure}[t]
  \centering
  \includegraphics[width=\columnwidth]{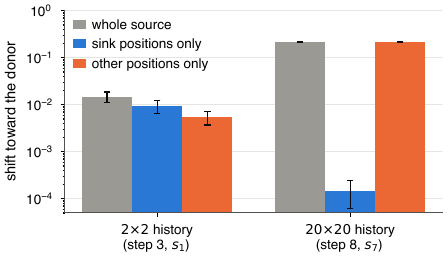}
  \caption{\textbf{On fine grids, content flows outside the sinks.} Prediction shift toward the donor (log scale) when cached K/V are swapped with those of a background-blurred twin: the whole source, only its sink positions, or only the other positions. 96 COCO scenes, 512 heads, recipient input, text and target fixed; 95\% scene-bootstrap intervals.}
  \label{fig:carriers}
\end{figure}

The same donor protocol as \cref{sec:earlycontent}, applied to the $20{\times}20$ history (step 8, source $\src7$), gives the opposite picture to the $2{\times}2$ scale (\cref{fig:carriers}). The whole-source swap has a large effect (projection $0.219$, NLL $+0.035$), about 15 times that of the $2{\times}2$ scale. The sinks detected at that step occupy on average 70 of 204{,}800 slots and hold 0.35\% of the attention; swapping them alone gives 0.04\% of the whole-source effect. Image-specific detail of this source travels through the many positions that never pass \cref{eq:sink}; to trace it one has to follow whole sources and heads, not sink labels. The shared write still gives later sinks a collective role (\cref{sec:notnop}).

\section{A Formation Path of Periodic-Grid Sinks}
\label{app:grid}

\begin{figure*}[t]
  \centering
  \includegraphics[width=\textwidth]{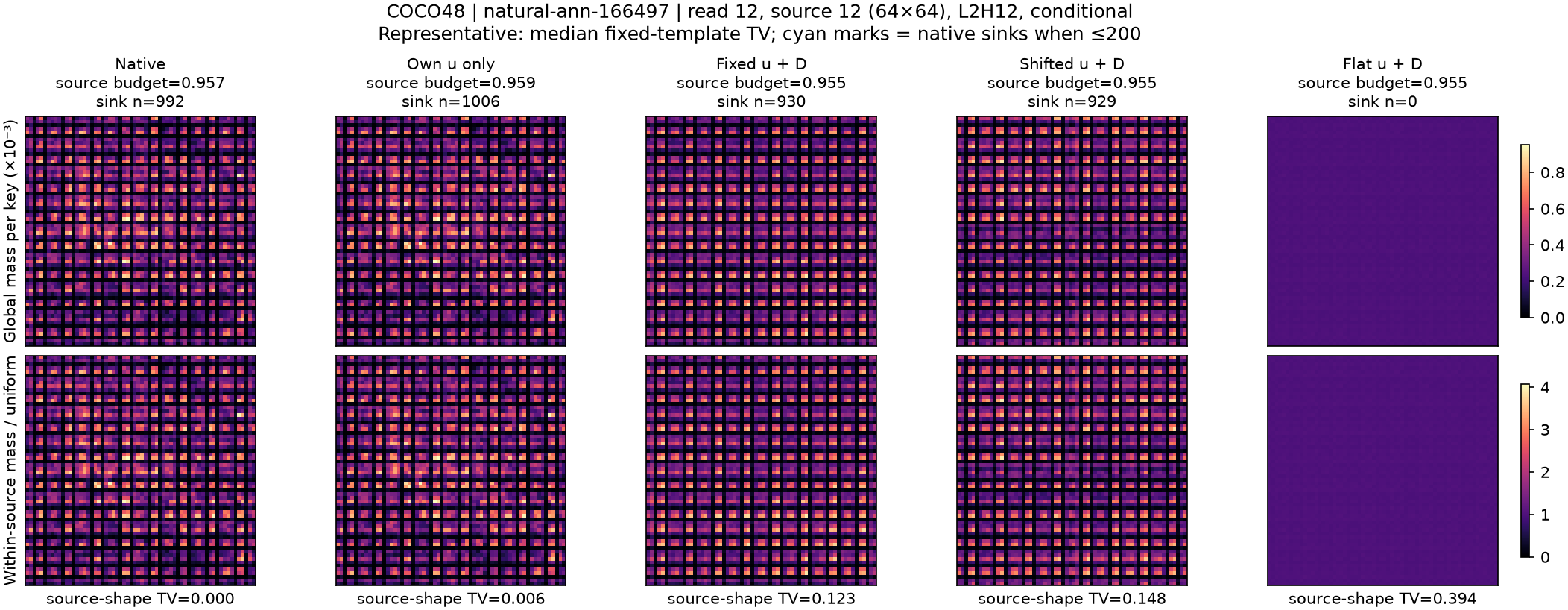}
  \caption{\textbf{L2H12 at step 12} on the current $64{\times}64$ grid. Columns: native; every query replaced by the grid-mean query (shape nearly unchanged); fixed cross-image template plus image residual; attention flattened inside the source (the source keeps 0.955 of the attention, sinks $992\to0$).}
  \label{fig:l2h12}
\end{figure*}

L2H12 is one of the heads that produce the most sinks at the final step: 960--1{,}016 per image in a periodic grid, 21--25\% of the current-scale count but about 2\% of total sink mass (\cref{fig:l2h12}). Its sink selection is set almost entirely by the query component shared across positions, consistent with \cref{sec:readers}. Shifting only the spatial phase of the old fine-scale caches ($\src{10}$, $\src{11}$) read by layer 0 moves the grid along a fixed chain on 24 held-out inputs and both CFG branches: old-cache geometry $\to$ layer-0 attention output $\to$ layer-0 FFN write $\to$ current-scale key before RoPE $\to$ sink selection of L2H12. Content perturbations of equal size do not reproduce it, and pairing native queries with the altered keys restores the new shape.

\section{Fixed Positions and Whole Sources}
\label{app:fixedsets}

\begin{table*}[t]
  \centering
  \small
  \setlength{\tabcolsep}{4pt}
  \begin{tabular}{@{}lcccccccc@{}}
  \toprule
  & \multicolumn{3}{c}{whole source} & \multicolumn{3}{c}{fixed set $F_{12}$, coarse reference} & \multicolumn{2}{c}{$F_{12}$ mass in layer 0} \\
  \cmidrule(lr){2-4}\cmidrule(lr){5-7}\cmidrule(l){8-9}
  Source & new, birth & new, step 12 & ref., step 12 & age 1 & age 3 & step 12 & current & later steps \\
  \midrule
  $\src2$ & 0.62/0.73 & 0.03/0.04 & 0.77/0.69 & 0.00/0.05 & 0.08/0.11 & 0.66/0.60 & 0.08/0.08 & 0.28--0.34 \\
  $\src3$ & 0.69/0.72 & 0.03/0.05 & 0.92/0.88 & 0.17/0.20 & 0.52/0.44 & 0.81/0.74 & 0.27/0.28 & 0.53--0.72 \\
  $\src4$ & 0.68/0.71 & 0.06/0.07 & 0.94/0.93 & 0.31/0.30 & 0.59/0.54 & 0.81/0.77 & 0.51/0.61 & 0.93--0.99 \\
  $\src5$ & 0.69/0.72 & 0.10/0.12 & 0.98/0.97 & 0.42/0.39 & 0.68/0.65 & 0.84/0.81 & 0.62/0.73 & 0.91--0.97 \\
  $\src6$ & 0.68/0.70 & 0.16/0.19 & 0.98/0.97 & 0.61/0.56 & 0.73/0.70 & 0.74/0.72 & 0.53/0.69 & 0.85--0.96 \\
  $\src7$ & 0.73/0.73 & 0.21/0.24 & 0.98/0.97 & 0.02/0.02 & 0.00/$-$0.01 & $-$0.02/$-$0.02 & 0.09/0.17 & 0.06--0.16 \\
  $\src8$ & 0.73/0.72 & 0.26/0.29 & 0.98/0.97 & 0.00/0.00 & 0.00/0.00 & 0.00/0.00 & -- & -- \\
  \bottomrule
  \end{tabular}
  \caption{\textbf{Fixed positions and whole sources} under the donor-V swap, COCO-96/Parti-96 means. ``new'': new-content alignment over all frequencies; ``ref.'' and the $F_{12}$ columns: coarse reference alignment (DC removed, up to 2 cycles per image). $F_{12}$ is the sink set of the source at step 12, held fixed at every step. Layer-0 share: fraction of $F_{12}$'s attention mass read by layer 0 when the source is current, and its range over later steps (both datasets); $F_{12}$ detected on the unconditional branch, ratio of input means.}
  \label{tab:fixedsets}
\end{table*}

\Cref{tab:fixedsets} complements \cref{sec:aging}. The re-detected sink set of a source at step $r$ and the fixed set $F_{12}$ differ because positions pass \cref{eq:sink} at different steps. For $\src5$, the coarse reference of the re-detected set jumps from $0.01$ to $0.47$/$0.46$ (COCO/Parti) between steps 9 and 10, on 96/96 inputs of each dataset, while that of $F_{12}$ rises from age 1. Only 4\% of $F_{12}$ passes the mean threshold at step 9, against 60\% at step 10, although the attention per position of the union of the two sets is the same at both steps; on that union the coarse reference is already $0.47$/$0.44$ at step 9. The jump of the re-detected set thus reflects which positions are selected, not a change in how a fixed position is read.

At an equal direct write, the rest of $\src5$ gives a smaller coarse reference projection than its re-detected sink set. The COCO and Parti differences are $(-2.2, -2.3){\times}10^{-3}$ at step 10 and $(-3.6, -4.0){\times}10^{-3}$ at step 12 (94--96 of 96 inputs). \Cref{app:equalwrite} repeats this test for every fixed set.

\section{Scale Embedding of the Reading Step}
\label{app:scaleembed}

Infinity adds a learned embedding of the current scale to the input of the first block only. If the reading step acted on a frozen source through this embedding, replacing it should change how layer 0 reads the source. We recompute layer 0 with the original normalization, projections and RoPE, replace one ingredient of its queries or of the source's keys, and read out the donor-V swap of the whole layer-0 slice of $\src5$ or $\src7$ (192 inputs). Replacing the query's scale embedding by that of any step from 6 to 12 changes the coarse reference of $\src5$ by at most $0.06$ at steps 10 and 12 (native $0.82$/$0.79$ and $0.85$/$0.82$), although the queries change substantially (median cosine to native down to $0.65$). Replacing it by an unused embedding or a random vector of the same norm gives the same result, and so does the layer-0 sink set alone ($0.47$/$0.46$ at step 10 under every query embedding). At step 6 the step-12 embedding does not raise the reference ($0.53$/$0.50$ native, $0.44$/$0.46$).

\section{Statistics and Inputs}
\label{app:stats}

Donor-V results on the held-out sets use the paired difference per input and a 95\% $t$ interval clustered by shared donor (48 donors for COCO-96, 32 for Parti-96). The background-blur results resample scenes (2{,}000 bootstraps), the text-pair results pairs (5{,}000), and the matched-training results images. Mean V uses leave-one-out discovery averages and the frozen discovery pool on held-out sets.

\begin{table*}[t]
  \centering
  \small
  \begin{tabularx}{\textwidth}{@{}lll>{\raggedright\arraybackslash}X@{}}
  \toprule
  Result & Inputs & Unit & \multicolumn{1}{l}{Relation to other sets} \\
  \midrule
  Discovery of all effects & COCO-48, Parti-32 & input & --- \\
  Held-out confirmation (\cref{sec:where,sec:midlate}) & COCO-96, Parti-96 & input & disjoint from discovery \\
  \addlinespace[4pt]
  Flip probe (\cref{sec:early}) & 16 + 64 prompts; Parti-96 & prompt & disjoint from each other and from Parti-32/96 \\
  Query-phase steering (\cref{sec:early}) & 96 prompts $\times$ 2 seeds & prompt & prompts of Parti-96 \\
  Blur content (\cref{sec:earlycontent}; App.~\ref{app:early}, \ref{app:carriers}) & 24 / 96 COCO scenes & scene & 24 new; 96 share images with COCO-96 \\
  Text attribute pairs (\cref{sec:earlycontent}) & 24 pairs (color, object, scene) & pair & disjoint from all Parti sets \\
  L2H12 formation path (App.~\ref{app:grid}) & 24 inputs & input & disjoint from formation and template sets \\
  \addlinespace[4pt]
  Hardware repeat (App.~\ref{app:hardware}) & 8 COCO + 8 Parti & input & recomputed on two GPU types \\
  Matched training (App.~\ref{app:toy}) & 64 COCO val images & image & same image--caption list for both models \\
  Free continuation (App.~\ref{app:freegen}) & Parti-96 & prompt & --- \\
  Other models (App.~\ref{app:crossmodel}) & 192 generations; 96 scenes & prompt, scene & as on Infinity-2B \\
  \bottomrule
  \end{tabularx}
  \caption{\textbf{Inputs behind each result.} Held-out confirmation also covers App.~\ref{app:fixedsets} and \ref{app:equalwrite}--\ref{app:refsize}. Seeds, blur strengths, layers, heads and steps are not counted as independent inputs.}
  \label{tab:inputs}
\end{table*}

\paragraph{Inputs} \Cref{tab:inputs} lists the inputs behind each result and the unit that the statistics treat as independent.

\paragraph{Sample size} The held-out sets test on new inputs the effects found on the discovery set, with inputs, mean-V pool and donor order fixed beforehand. Enlarging the sample mainly narrowed the intervals; it overturned none of the conclusions. Because interval widths shrink only as $1/\sqrt{n}$, this narrowing has reached diminishing returns: further inputs would refine the estimates, not change them.

\paragraph{Readout} $Z$ is the expected latent update of the intervened step with the prefix fixed by teacher forcing. The two CFG branches are combined at Infinity's guidance scale of 3 and temperature 0.5, and the softmax of each bit gives its expected sign, scaled to $\pm1/\sqrt{32}$. An update on a $w{\times}w$ grid is upsampled to $64{\times}64$ and transformed by an orthonormal DCT-II; new-content alignment keeps all frequencies. The coarse band keeps radial frequencies in $(0,2]$ cycles per image that the source's birth grid can express. A projection is the signed dot product of the output change with the unit direction; the cosine also divides by the norm of the change.

\paragraph{Directions} The reference direction of source $s$ is the difference between the donor's and the recipient's accumulated hard latents before $s$ is written, which excludes $s$'s own update. The new-content direction is the donor's native expected update at the step minus the recipient's.

\paragraph{Edits} Sinks are detected separately for every layer, head and CFG branch. Edits act on the conditional branch only, so the unconditional logits stay bit-identical; readouts use the CFG combination unless stated. Held-out recipients take donors from the discovery set of their dataset in a fixed order, each COCO donor serving two recipients and each Parti donor three; on the discovery set the donor is the next input in a frozen cyclic order. A pair stays fixed across steps, and the donor supplies V at the recipient's exact layer, source, head and position.

\paragraph{Equal direct write} The direct write $U_l$ of an edit at layer $l$ is its attention-weighted value change projected through $W_O$ and scaled by the block's condition-dependent gain on the attention branch. Two edits are compared at equal $\sum_l\lVert U_l\rVert_2$: the value change of the larger side is scaled by one common factor and written back in BF16, and the realized write enters the comparison.

\paragraph{Shapley shares} For two groups $S$ and $O$ of positions, $\phi_S=\tfrac12[(\ell_S-\ell_\varnothing)+(\ell_{S\cup O}-\ell_O)]$ on centered conditional bit logits $\ell$, so that $\phi_S+\phi_O=\ell_{S\cup O}-\ell_\varnothing$ exactly.

\paragraph{Reporting} Results are given per dataset; the matched-training results compare a tiny Infinity with a tiny LlamaGen-T2I~\cite{sun2024llamagen} (\cref{app:toy}). Counts such as 96/96 give the inputs whose paired difference has the stated sign. Cosines are defined on nonempty sets only, and projections count an empty set as zero.

\section{Competing Explanations Ruled Out}
\label{app:ruledout}

\begin{table*}[t]
  \centering
  \small
  \begin{tabular}{@{}>{\raggedright\arraybackslash}p{0.36\textwidth}>{\raggedright\arraybackslash}p{0.60\textwidth}@{}}
  \toprule
  Explanation tested & Result \\
  \midrule
  Visual AR sinks are mainly the first ($1{\times}1$) token & The $2{\times}2$ right column is more frequent; the $2{\times}2$ vs.\ $1{\times}1$ difference averages 1.14 points and changes sign across steps (App.~\ref{app:early}) \\ \addlinespace[3pt]
  The keys set where the $2{\times}2$ sink sits & The four keys are identical before RoPE; rewriting the query phase moves the sink (\cref{sec:formation}), rewriting the key phase does not \\ \addlinespace[3pt]
  The count shift is the same sinks migrating in space & Count and mass come mainly from different layers (0--7 vs.\ 24--31); the count grows with the number of candidate positions \\ \addlinespace[3pt]
  Later sinks follow object semantics & Moving an object by half the image leaves $8{\times}8$ sinks in place (8/8): they follow the input grid (\cref{sec:readers}) \\ \addlinespace[3pt]
  The step-10 jump of $\src5$ is a sudden change in how it is read & At fixed positions the reference rises from age 1; the jump comes from positions crossing $4/N$ (App.~\ref{app:fixedsets}) \\ \addlinespace[3pt]
  Layer-0 reading is needed for the reference & $\src2$ keeps 66--72\% of its fixed sink mass outside layer 0 and still reaches $0.66$/$0.60$ at step 12 (App.~\ref{app:layers}) \\ \addlinespace[3pt]
  The sinks of $\src7$--$\src{10}$ carry a different reference & Directions built from the source's own added content, post-birth content or shared older history reveal no strong reference in them \\
  \bottomrule
  \end{tabular}
  \caption{\textbf{Intuitive explanations that the data reject.}}
  \label{tab:ruledout}
\end{table*}

\Cref{tab:ruledout} lists explanations that our interventions rule out. They sharpen the main claims: early sinks are not a first-token effect, the count shift is not migration, and the aged-source reference builds up step by step rather than switching at one step, without requiring layer-0 reading.

\section{Matched-Training Controls}
\label{app:toy}

\begin{figure*}[t]
  \centering
  \includegraphics[width=\textwidth]{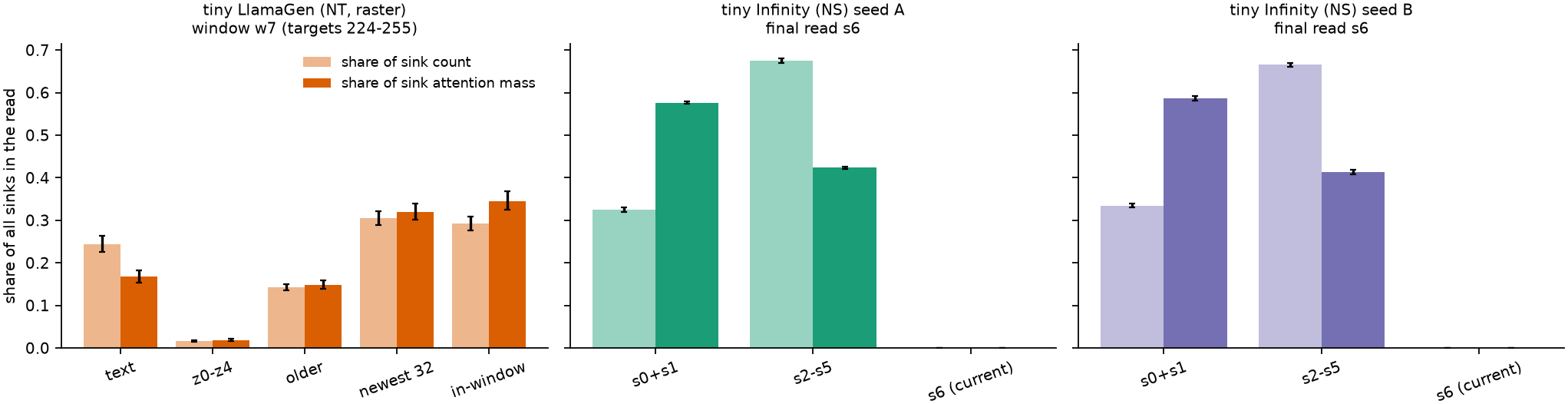}
  \caption{\textbf{Next-token vs.\ next-scale under matched training.} Share of sink count (light) and sink mass (dark) by key group at the final step, after 2{,}365{,}824 identical COCO exposures. Left: tiny LlamaGen (raster next-token prediction), window of targets 224--255. Middle and right: tiny Infinity, two seeds, final step $\src6$. 64 COCO val images, real prefixes, 95\% intervals over images.}
  \label{fig:toy}
\end{figure*}

\Cref{sec:discussion} cites matched-training controls for two claims: that the fixed early sink comes from next-scale prediction rather than from visual tokens as such, and that a learned sink bias does not turn the early sinks into idle outlets. To compare architectures under identical conditions, we trained small models from scratch on COCO with one shared exposure sequence and batch size 128: a tiny Infinity (8 layers $\times$ 4 heads, 7 scales up to $16{\times}16$ token resolution) and a tiny LlamaGen-T2I, a raster next-token model of matched training budget (\cref{tab:toyconfig}). Five Infinity baseline variants share seed and initialization: the baseline, 50\% p-RoPE (RoPE kept only on the higher-frequency half of each axis), no position encoding (NoPE), four fixed registers and four registers updated at every scale. All analyses use 64 COCO val images with prefixes encoded from the real images, no CFG, the sink rule of \cref{eq:sink}, and checkpoints at 2{,}365{,}824 exposures (20 epochs); a 40-epoch pair reproduces the next-token comparison.

\paragraph{Seeds} Seed A trains the tiny Infinity on the same exposure sequence as the tiny LlamaGen. Seed B has its own initialization and exposure sequence and is the baseline of the five variants and of the sink-bias model. Seed C forms a second matched pair: a tiny Infinity and a tiny LlamaGen trained on one shared exposure sequence, plus all variants retrained from the seed-C initialization. Every variant is compared with the baseline of its own seed.

\begin{table}[t]
  \centering
  \footnotesize
  \setlength{\tabcolsep}{2.5pt}
  \begin{tabular}{@{}lcccc@{}}
  \toprule
  & \multicolumn{2}{c}{pair 1 (seed A)} & \multicolumn{2}{c}{pair 2 (seed C)} \\
  \cmidrule(lr){2-3}\cmidrule(l){4-5}
  Final step & NT & NS & NT & NS \\
  \midrule
  Earliest keys, share of sink mass & 1.8\% & 57.6\% & 1.5\% & 49.0\% \\
  Earliest keys, mass $-$ count share & 0.2 pp & 25.1 pp & 0.1 pp & 22.1 pp \\
  Flip: stay $-$ mirror, earliest group & $+0.10$ & $+0.36$ & $0.00$ & $+0.89$ \\
  Earliest sinks, zero-V $\Delta$NLL & $-0.005$ & $+0.569$ & $-0.002$ & $+0.406$ \\
  \bottomrule
  \end{tabular}
  \caption{\textbf{Tiny next-token (NT) vs.\ next-scale (NS) models}, two matched pairs. Seed B of Infinity agrees: 58.7\%, 25.3 pp, $+0.27$ with the flip measured at $\src4$, $+0.288$. Earliest keys: $z_0$--$z_4$ for next-token, $\src0{+}\src1$ for next-scale. $\Delta$NLL in nats per position: the 32 bits of an Infinity position summed, one code of 16{,}384 for LlamaGen.}
  \label{tab:toy}
\end{table}

\begin{table}[t]
  \centering
  \small
  \setlength{\tabcolsep}{4pt}
  \begin{tabular}{@{}lll@{}}
  \toprule
  & tiny Infinity & tiny LlamaGen \\
  \midrule
  Parameters & 40.5M & 45.4M \\
  Depth / width / heads & 8 / 512 / 4 & 8 / 512 / 8 \\
  Positions & 7 scales, 521 & $16{\times}16$ raster, 256 \\
  Code per position & 32 bits & 1 of 16{,}384 \\
  Tokenizer (frozen) & Infinity BSQ & LlamaGen VQ \\
  AdamW $(\beta_1,\beta_2)$, clip & $(0.9, 0.97)$, 5 & $(0.9, 0.95)$, 1 \\
  \midrule
  \multicolumn{3}{@{}l}{\emph{Shared}} \\
  Text encoder & \multicolumn{2}{l}{FLAN-T5-XL (frozen)} \\
  Batch, precision & \multicolumn{2}{l}{128, BF16} \\
  Weight decay & \multicolumn{2}{l}{0.05} \\
  Learning rate & \multicolumn{2}{l}{peak $3{\times}10^{-4}$, 3\% warmup} \\
  Schedule & \multicolumn{2}{l}{cosine over 60 epochs} \\
  Analyzed at & \multicolumn{2}{l}{18{,}483 updates (20 epochs)} \\
  \bottomrule
  \end{tabular}
  \caption{\textbf{Training of the tiny models.}}
  \label{tab:toyconfig}
\end{table}

\paragraph{Next-token vs.\ next-scale} The next-token model has no fixed early sink: its first five visual keys hold 1.8\% of its sink mass, and its sinks sit on text tokens and recent keys (\cref{fig:toy}, \cref{tab:toy}). In the next-scale model the two earliest scales hold 57.6\%, and the count--mass separation of \cref{sec:where} appears only there (25.1 vs.\ 0.2 points). Its $2{\times}2$ sinks stay in their cell after a flip, whereas the next-token model's first-row preference is close to the row-preserving chance level. Zeroing the values of the earliest sinks costs the next-scale model $+0.569$ nats per position, with mean V restoring almost all of it, and costs the next-token model nothing; its text sinks also have small values (median norm ratio 0.43), closer to the language-model picture. For $\src2$/$\src3$ the new-content alignment under a donor-V swap falls from 0.29--0.35 as current to about 0 at later steps, the synthesis half of the role shift of \cref{sec:aging}.

\paragraph{The second matched pair agrees} With seed C every comparison of \cref{tab:toy} reproduces. The flip separates the two even more clearly: the next-scale model's $2{\times}2$ sinks stay in their cell (stay $-$ mirror $+0.89$), while the next-token model's first-row sinks reappear at the mirror cell exactly as often as at the original one (0.45 each, row-preserving chance 0.44).

\paragraph{A learned sink bias leaves the early sinks in use} As in the learned sink biases of \cref{sec:discussion}, we add one learnable logit per layer and head to the softmax denominator, initialized at zero, and retrain from the seed-B initialization and exposure sequence. The bias takes $0.145\%$ of the attention. The share of $\src0{+}\src1$ in sink mass falls by $10.7$ points, from 58.7\% to 48.1\%, on 64/64 images, and the prediction NLL is unchanged. The early sinks do not become idle: zeroing their values costs more than before, $0.0107$ instead of $0.0090$ nats per bit (58/64 images). With seed C the share falls by $10.0$ points and the zero-V cost does not fall ($+3{\times}10^{-4}$). Even with a free place to put unwanted attention, the early scales still hold 39--48\% of the sink mass. A per-head output gate (\cref{sec:discussion}), computed in FP32 from each position's hidden state and initialized open, changes the early share by at most 1.3 points with either seed.

\paragraph{Registers and position encoding} Registers do not absorb the early sinks: both register types \emph{raise} the share of $\src0{+}\src1$ in the sink mass of visual keys, by 8.5--23.3 points across both seeds. NoPE splits the four $2{\times}2$ cells exactly evenly, as \cref{eq:mix} predicts when no phase distinguishes identical inputs, and removes the advantage of the original site after a flip ($0.076\to0$ with seed C), but raises the prediction NLL by $0.018$ nats per bit with both seeds; the other variants stay within $0.001$ of their baseline. Removing the position preference is possible, but it is not free.

\section{Hardware Sensitivity}
\label{app:hardware}

Sinks are re-detected on each device, and small numerical differences can move a key across the threshold of \cref{eq:sink}. We repeated the conclusions most sensitive to the local layout of sinks on an RTX~4090D and an A800-SXM4 with identical frozen histories (16 inputs). The reader reorganization is unchanged (profile cosine $0.519$ vs.\ $0.519$ for current$\to$previous; $0.985$ vs.\ $0.985$ in history). The jump of the re-detected $\src5$ sink set between steps 9 and 10 (\cref{app:fixedsets}; here over all frequencies) is $0.089{\to}0.467$ and $0.092{\to}0.472$, with 16/16 inputs rising on both; at age 5, $\src5$ and $\src6$ each exceed $\src7$ on 16/16. The query-phase relocation of \cref{sec:formation} moves the sink from the right to the left column on 34/34 pairs on both devices, and the formation path of \cref{app:grid} passes on all 24 inputs (sink-set Jaccard $\ge0.99$ across devices). The tiny models were trained on both an RTX~4090D and an RTX~4090; the same 1{,}024-step segment gives validation losses within $2.4\times10^{-5}$ on the two devices.

\section{Deleting History Sinks}
\label{app:gallery}

\begin{figure*}[!t]
  \centering
  \includegraphics[width=0.68\textwidth]{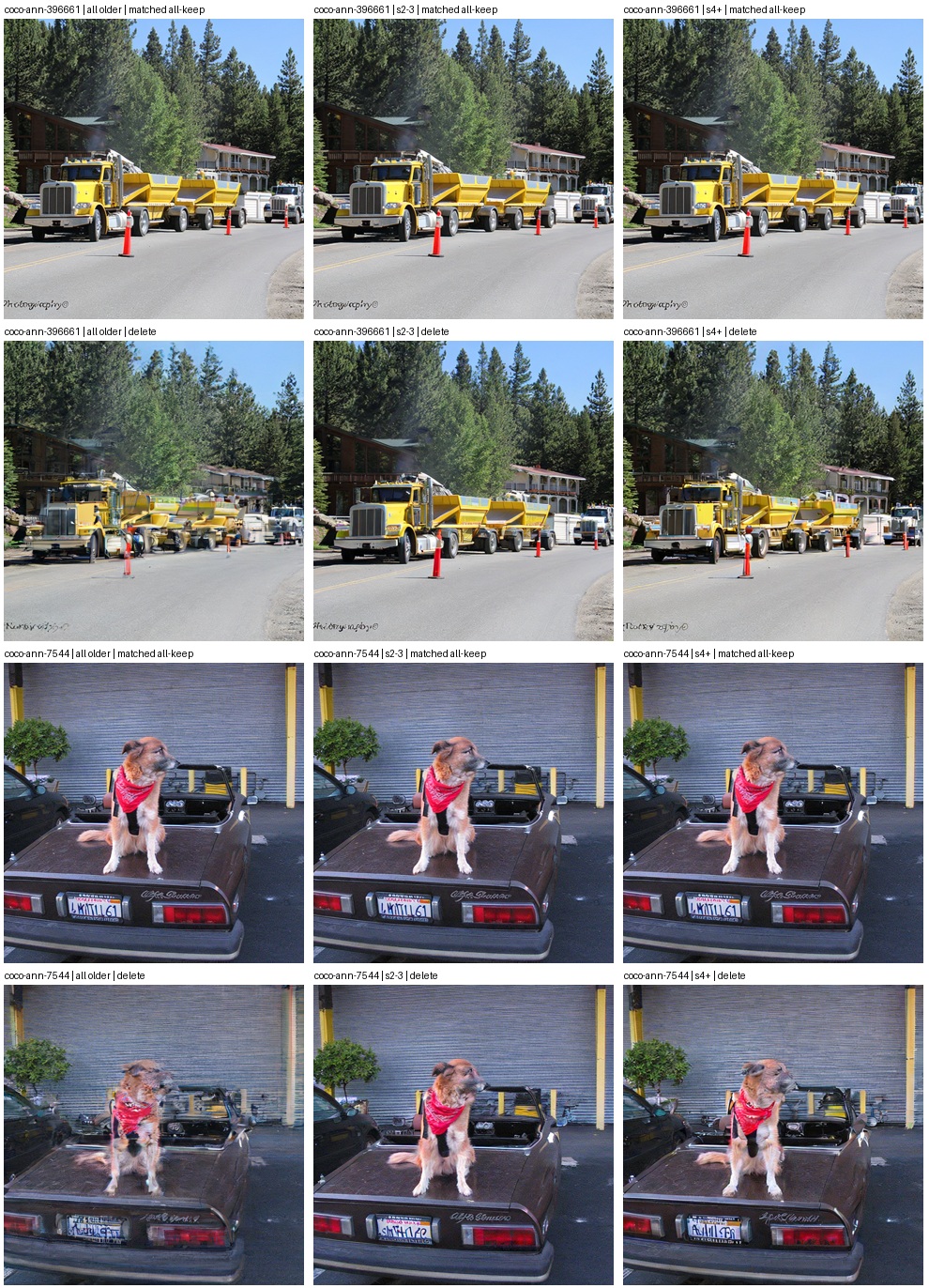}
  \caption{\textbf{Deleting history sink sets} on two COCO images. Top row of each pair: matched keep-all control; bottom row: deletion of all history ($s\ge2$), only $\src2$--$\src3$, or only $s\ge4$. Removing all history sinks produces widespread ghosting; removing either half alone is much milder.}
  \label{fig:gallery}
\end{figure*}

\Cref{fig:gallery} shows free continuations after deleting history sink sets at step 10. On discovery images at that step, deleting the sink sets of history sources from $\src4$ on changes 38.5\% of sampled bits and visibly reshapes car bodies, windows and plates.

\section{Sink Specificity at Equal Write}
\label{app:equalwrite}

\begin{table}[t]
  \centering
  \footnotesize
  \setlength{\tabcolsep}{3.5pt}
  \begin{tabular}{@{}lrrrrrr@{}}
  \toprule
  & \multicolumn{2}{c}{age 1} & \multicolumn{2}{c}{age 3} & \multicolumn{2}{c}{step 12} \\
  \cmidrule(lr){2-3}\cmidrule(lr){4-5}\cmidrule(l){6-7}
  Source & COCO & Parti & COCO & Parti & COCO & Parti \\
  \midrule
  $\src2$ & $-$6.25 & $-$3.42 & $-$6.54 & $-$3.78 & 0.14 & 0.34 \\
  $\src3$ & $-$0.21 & 1.20 & 0.53 & 0.67 & 1.40 & 1.33 \\
  $\src4$ & 2.81 & 2.98 & 4.17 & 3.90 & 2.93 & 2.99 \\
  $\src5$ & 3.46 & 3.66 & 5.61 & 5.80 & 3.63 & 4.00 \\
  $\src6$ & 6.23 & 6.29 & 5.62 & 6.15 & 5.16 & 5.81 \\
  $\src7$ & $-$1.31 & $-$1.24 & $-$1.38 & $-$1.37 & $-$1.22 & $-$1.39 \\
  $\src8$ & $-$0.05 & $-$0.01 & $-$0.13 & $-$0.04 & $-$0.05 & $-$0.02 \\
  \bottomrule
  \end{tabular}
  \caption{\textbf{Fixed sink set minus the rest of the source at equal direct write.} Coarse reference projection of the donor-V swap of $F_{12}$ minus that of the remaining positions of the same source, scaled to the same $\sum_l\lVert U_l\rVert_2$; $\times10^{-3}$, means over 96 inputs per dataset. The sign holds on 92--96 of 96 inputs for $\src4$--$\src6$ at every age and on 96/96 for $\src7$. All intervals exclude zero except $\src3$ at age 1 on COCO.}
  \label{tab:equalwrite}
\end{table}

\Cref{sec:aging} states that, at an equal direct write, the sinks of $\src5$ carry more of the reference than the rest of the source. \Cref{tab:equalwrite} extends this test to every source from $\src2$ to $\src8$ and to the fixed set $F_{12}$ at three ages. The per-unit advantage of the sinks follows the same scale boundary as the native readout of \cref{fig:aging}.

\paragraph{$\src3$--$\src6$: the sinks are the more efficient carrier} For $\src4$--$\src6$ the fixed set moves the prediction further along the reference than an equal write by the rest of the source at every tested age, on 92--96 of 96 inputs. For $\src3$ the advantage appears from age 3 on. The sink advantage thus emerges as the source ages, as the reference itself does (\cref{tab:fixedsets}).

\paragraph{$\src2$: no advantage until step 12} At ages 1 and 3 the rest of $\src2$ carries more of the reference per unit write, and at step 12 the sinks lead only slightly. $\src2$ is also the source whose reference rises latest at fixed positions (\cref{tab:fixedsets}), and the only one read mostly outside layer 0 (\cref{app:layers}).

\paragraph{$\src7$: the reference is outside the sinks} At $20{\times}20$ the rest of the source wins on 96/96 inputs at every age, matching the zero native alignment of its fixed set. At step 12 the rest of $\src7$, scaled down to the write of the sinks, still aligns with the reference at $0.96$/$0.93$, against $-0.02$/$-0.02$ for the sinks.

\paragraph{Specificity and alignment} The rest of $\src2$--$\src6$ also points along the reference (\cref{app:layers}); the equal-write test asks how far one unit of write moves the prediction there. At step 12 the sinks of $\src3$--$\src6$ deliver 3--6 times as much reference projection as the same write placed on the rest of the source.

\paragraph{Matching} The realized writes of the two sides agree to within a median relative error of at most 7\% for $\src2$--$\src7$ (maximum 11\%). For $\src8$, whose fixed set holds almost no mass, the median error reaches 70\% and its row is not interpreted.

\section{Which Layers Read the Reference}
\label{app:layers}

\begin{table*}[t]
  \centering
  \small
  \setlength{\tabcolsep}{4pt}
  \begin{tabular}{@{}lcccccccc@{}}
  \toprule
  & \multicolumn{2}{c}{fixed set $F_{12}$} & \multicolumn{2}{c}{rest of the source} & \multicolumn{2}{c}{$F_{12}$ in layer 0} & \multicolumn{2}{c}{projection per write ($\times10^{-3}$)} \\
  \cmidrule(lr){2-3}\cmidrule(lr){4-5}\cmidrule(lr){6-7}\cmidrule(l){8-9}
  Source & layer 0 & layers 1--31 & layer 0 & layers 1--31 & slots & attention & $F_{12}$, layer 0 & rest, layers 1--31 \\
  \midrule
  $\src2$ & 0.64/0.58 & 0.21/0.17 & 0.01/0.00 & 0.77/0.61 & 1.37\% & 25.4\% & 0.63 & 0.04 \\
  $\src3$ & 0.79/0.72 & 0.45/0.37 & 0.01/0.01 & 0.93/0.90 & 1.40\% & 32.6\% & 1.22 & 0.08 \\
  $\src4$ & 0.81/0.77 & 0.01/0.00 & 0.29/0.26 & 0.97/0.96 & 1.38\% & 42.7\% & 1.45 & 0.14 \\
  $\src5$ & 0.84/0.81 & 0.00/0.00 & 0.36/0.35 & 0.98/0.98 & 0.86\% & 25.1\% & 1.60 & 0.24 \\
  $\src6$ & 0.74/0.72 & 0.00/0.00 & 0.47/0.46 & 0.98/0.98 & 0.32\% & 8.9\% & 1.62 & 0.21 \\
  $\src7$ & $-$0.02/$-$0.02 & 0.01/0.00 & 0.86/0.84 & 0.98/0.98 & 0.01\% & 0.3\% & $-$0.23 & 0.19 \\
  $\src8$ & -- & 0.00/0.00 & 0.12/0.16 & 0.98/0.97 & 0 & 0 & -- & 0.15 \\
  \bottomrule
  \end{tabular}
  \caption{\textbf{Layer groups of each source at step 12.} Donor-V swap restricted to the layer-0 or layer-1--31 part of the fixed set $F_{12}$ or of the rest of the source; coarse reference alignment, COCO-96/Parti-96. ``$F_{12}$ in layer 0'': its share of the source's slots and of the attention the source receives (COCO-96). Last two columns: coarse reference projection per unit of direct write (COCO-96). $\src8$ has no layer-0 sinks.}
  \label{tab:layers}
\end{table*}

\Cref{sec:aging} reports that layer 0 takes over the reading of $\src4$--$\src6$ as they age. \Cref{tab:layers} splits each source at step 12 into four parts, sinks and rest in layer 0 and in layers 1--31, and asks where the reference is read.

\paragraph{The layer-0 sinks of $\src2$--$\src6$ concentrate the reference} In layer 0 the fixed set occupies 0.3--1.4\% of the source's slots but receives 9--43\% of the attention to the source, and its donor-V swap aligns with the reference at $0.58$--$0.84$. Per unit of direct write, its reference projection is 7--18 times that of the rest of the source in layers 1--31.

\paragraph{The rest of the source carries the reference too} Swapped together, the remaining positions in layers 1--31 align with the reference at $0.77$--$0.98$ for every source from $\src2$ to $\src8$. This is the whole-source shift of \cref{sec:aging}: the reference is read throughout the network; what changes with scale is whether the sinks concentrate it.

\paragraph{Sinks of $\src2$ and $\src3$ in deeper layers} For $\src4$--$\src6$, the fixed-set positions outside layer 0 carry no reference ($\le0.01$). For $\src2$ and $\src3$ they still align at $0.17$--$0.45$, consistent with \cref{tab:ruledout}: layer-0 reading is not necessary for the sinks of a coarse source to carry the reference.

\paragraph{$\src7$} Its layer-0 sinks are almost absent (0.01\% of slots) and carry no reference, while the rest of its layer 0 aligns at $0.86$/$0.84$. Layer 0 thus reads $\src7$ outside its sinks.

\section{Robustness to the Sink Threshold}
\label{app:thresholds}

\begin{table*}[t]
  \centering
  \small
  \setlength{\tabcolsep}{4pt}
  \begin{tabular}{@{}lcccccccc@{}}
  \toprule
  & \multicolumn{4}{c}{coarse reference alignment, step 12} & \multicolumn{4}{c}{shared-V recovery $R$, step 12} \\
  \cmidrule(lr){2-5}\cmidrule(l){6-9}
  Source & $4/N$ & $3/N$ & $8/N$ & 75\% cov. & $4/N$ & $3/N$ & $8/N$ & 75\% cov. \\
  \midrule
  $\src2$ & 0.66/0.60 & 0.66/0.60 & 0.66/0.60 & 0.66/0.60 & 0.90/0.91 & 0.90/0.91 & 0.90/0.91 & 0.90/0.91 \\
  $\src3$ & 0.81/0.74 & 0.81/0.74 & 0.80/0.73 & 0.79/0.72 & 0.50/0.49 & 0.49/0.48 & 0.50/0.49 & 0.50/0.49 \\
  $\src4$ & 0.81/0.77 & 0.81/0.77 & 0.81/0.77 & 0.37/0.36 & 0.90/0.86 & 0.90/0.86 & 0.90/0.86 & 0.91/0.90 \\
  $\src5$ & 0.84/0.81 & 0.84/0.81 & 0.84/0.81 & 0.54/0.53 & 0.60/0.62 & 0.60/0.62 & 0.61/0.63 & 0.69/0.71 \\
  $\src6$ & 0.74/0.72 & 0.74/0.72 & 0.75/0.72 & $-$0.01/0.02 & 0.21/0.16 & 0.20/0.15 & 0.20/0.15 & 0.02/0.02 \\
  \bottomrule
  \end{tabular}
  \caption{\textbf{Main readouts under four sink thresholds}, COCO-96/Parti-96. $4/N$: \cref{eq:sink}; $3/N$ and $8/N$ change the mean threshold, ``75\% cov.''\ raises the query coverage from one half to three quarters at $4/N$. Re-detected sink sets of $\src2$--$\src6$ at step 12 (\cref{fig:aging}a, b).}
  \label{tab:thresholds}
\end{table*}

The sink rule of \cref{eq:sink} fixes two thresholds. \Cref{sec:where} reports that the early share of sink mass stays between 60\% and 77\% for mean thresholds from $3/N$ to $8/N$ and for 75\% coverage. We repeat the two other threshold-dependent analyses under the same four rules: the aged sink sets of \cref{sec:aging} (\cref{tab:thresholds}) and the history role sets of \cref{sec:notnop}.

\paragraph{Mean threshold: no conclusion moves} From $3/N$ to $8/N$ the step-12 reference alignment of every aged sink set changes by at most $0.01$, and $R$ by at most $0.01$. As the current scale, the same sets align at $-0.03$ to $0.09$ under every rule. For history sink sets zero V moves the prediction 6--11 times as far as mean V, and deleting further still, on 192/192 inputs under every rule.

\paragraph{Coverage: the reference of $\src4$--$\src6$ needs its broadly read positions} Requiring 75\% of queries above $2/N$ lowers the step-12 alignment of $\src4$, $\src5$ and $\src6$ to $0.37$, $0.54$ and about zero, while $\src2$ and $\src3$ keep theirs. The stricter rule removes positions that the reference depends on: for $\src6$ the remaining set holds 1.0\% of the attention to the source, against 12.7\% at $3/N$, and its layer-0 share of sink mass falls from 90\% to 46\%. These sources thus get most of their reference from positions read by 50--75\% of queries.

\paragraph{Timing} At $8/N$ the re-detected set of $\src5$ has not yet jumped by step 10 (\cref{app:fixedsets}), while its step-12 alignment is unchanged. Thresholds shift when a position is first counted as a sink, not how the mature cache is read.

\paragraph{Current and previous sets} At $3/N$, $4/N$ and 75\% coverage, zero V exceeds mean V for current sets on 77--96 of 96 inputs per dataset and for previous sets on 96/96. At $8/N$ these sets shrink to a few dozen slots (current) and one or two (previous), too few to separate the two edits.

\section{Size and Specificity of the Reference}
\label{app:refsize}

\begin{table*}[t]
  \centering
  \small
  \setlength{\tabcolsep}{4pt}
  \begin{tabular}{@{}lccccc@{}}
  \toprule
  Source & alignment & projection / native & phase-random pct. & mismatched donor & permuted direction \\
  \midrule
  $\src2$ & 0.66/0.60 & 0.08/0.06 & 100.0/99.7 & $-$0.01/0.04 & 0.00/$-$0.01 \\
  $\src3$ & 0.81/0.74 & 0.18/0.14 & 100.0/100.0 & 0.01/0.01 & 0.00/0.00 \\
  $\src4$ & 0.81/0.77 & 0.32/0.25 & 100.0/100.0 & 0.02/0.00 & $-$0.04/$-$0.03 \\
  $\src5$ & 0.84/0.81 & 0.42/0.36 & 100.0/100.0 & 0.02/$-$0.01 & 0.00/0.00 \\
  $\src6$ & 0.74/0.72 & 0.58/0.50 & 100.0/100.0 & 0.03/$-$0.02 & $-$0.02/$-$0.04 \\
  $\src7$ & $-$0.02/$-$0.02 & 0.00/0.00 & 45.5/41.2 & 0.00/$-$0.01 & $-$0.01/0.00 \\
  $\src8$ & 0.00/0.00 & 0.00/0.00 & 49.9/48.6 & $-$0.01/0.00 & 0.00/0.00 \\
  \bottomrule
  \end{tabular}
  \caption{\textbf{Size and controls of the step-12 reference} of each source's sink set, COCO-96/Parti-96, coarse band. ``projection / native'': coarse reference projection of the donor-V swap as a share of the norm of the native update in the same band. ``phase-random pct.'': mean percentile of the true direction among 200 phase-randomized directions per input. Mismatched donor and permuted direction: alignment with the reference of another input, or with a direction whose 4{,}096 positions are permuted.}
  \label{tab:refsize}
\end{table*}

\Cref{sec:aging} states that the reference carried by aged sink sets is specific to what the image already contains. \Cref{tab:refsize} gives its size and the three controls for every source.

\paragraph{The reference is a large part of the coarse update} At step 12 the donor-V swap of the sink set of $\src2$ moves the coarse band of the prediction by 6--8\% of the native update in that band; the share grows with the source, to 50--58\% for $\src6$. For the sink sets of $\src7$ and $\src8$ it is zero.

\paragraph{Specific to the image} For $\src2$--$\src6$ the true reference direction lies at or above the 99.7th percentile of 200 phase-randomized directions on both datasets. Pointing the readout at the reference of a different input, or at a spatially permuted version of the true one, gives alignments within $0.04$ of zero. For $\src7$ and $\src8$ the true direction sits near the 50th percentile, where random directions lie.

\paragraph{Prediction cost} Zeroing the values of the aged sink sets of $\src2$--$\src6$ on the conditional branch raises the step-12 NLL of the true targets by $3{\times}10^{-4}$ to $4{\times}10^{-2}$ nats per bit. For $\src7$ and $\src8$ alone the cost is near zero; the effect of \cref{fig:notnop} comes from editing the sink sets of all history sources together.

\section{The Reference in Free Continuation}
\label{app:freegen}

\begin{table}[t]
  \centering
  \small
  \setlength{\tabcolsep}{3pt}
  \begin{tabular}{@{}lcccc@{}}
  \toprule
  & \multicolumn{2}{c}{edit at step 10} & \multicolumn{2}{c}{edit at step 12} \\
  \cmidrule(lr){2-3}\cmidrule(l){4-5}
  Edit of $\src5$ & alignment & coeff. & alignment & coeff. \\
  \midrule
  whole source & 0.84 \scriptsize(95) & 0.046 & 0.81 \scriptsize(95) & 0.036 \\
  whole, wrong donor & 0.32 \scriptsize(83) & 0.017 & 0.28 \scriptsize(79) & 0.013 \\
  sink set & $-$0.09 \scriptsize(32) & $-$0.001 & 0.56 \scriptsize(84) & 0.009 \\
  rest, equal write & 0.08 \scriptsize(61) & 0.001 & 0.63 \scriptsize(96) & 0.002 \\
  \bottomrule
  \end{tabular}
  \caption{\textbf{Donor-V swap of $\src5$ followed by free generation}, Parti-96. Alignment of the change of the final RGB image with the donor's earlier image in the coarse band; in parentheses, inputs with positive alignment. ``coeff.'': regression coefficient of the change on that direction. The wrong donor is the next image of the donor order, while the direction stays that of the true donor.}
  \label{tab:freegen}
\end{table}

\Cref{sec:aging} measures the reference with a one-step readout, because free continuation mixes the edit with the divergence of later sampling. \Cref{tab:freegen} asks whether the reference also reaches the final image. We swap the conditional V of $\src5$ once, at step 10 or step 12, let the model generate the remaining steps with the native sampling noise, then decode and project the RGB change onto the donor's earlier image in the coarse band (DC removed, up to 2 cycles per image).

\paragraph{The reference reaches the final image} The whole-source swap pulls the final layout toward the donor's earlier image (alignment $0.84$ at step 10, $0.81$ at step 12, on 95/96 prompts). A wrong donor, read against the true donor's image, gives less than half of this. At step 12 the sink set of $\src5$ aligns at $0.56$, and its regression coefficient is about five times that of the rest of the source at equal direct write ($0.009$ vs.\ $0.002$): in the decoded image as in the one-step readout, the sink positions are the more efficient carrier.

\paragraph{After an edit at step 10} Two further sampled steps follow. The whole-source effect survives them, while the partial edits, the sink set and the rest of the source at equal write alike ($-0.09$ and $0.08$), are small against the trajectory changes that sampling at steps 11 and 12 introduces.

\paragraph{Image quality and objects} No edit changes the two image-quality metrics of \cref{sec:formation}, MUSIQ and MANIQA, by more than 0.18 and 0.004 on average. A Grounding DINO-Tiny~\cite{liu2024groundingdino} box of the prompt's main object does not move toward the donor's box under any edit, the whole source included (79 prompts with a matched box; all intervals include zero): the reference sets coarse layout, not object placement.

\section{Other Next-Scale Models}
\label{app:crossmodel}

\begin{table*}[t]
  \centering
  \footnotesize
  \setlength{\tabcolsep}{3pt}
  \begin{tabular}{@{}lcccccc@{}}
  \toprule
  Model & early mass / count & flip & V-only donor shift & new content, $12{\times}12$ & sinks lead at equal write & rest leads from \\
  \midrule
  STAR-T2I D30-1024 & 73.1\% / 7.4\% & 96/96 & 0.030 & 0.62 $\to$ 0.19 & $4{\times}4$, $5{\times}5$ & $7{\times}7$ \\
  Switti-1024-AR & 75.5\% / 15.3\% & 96/96 & 0.012 & 0.63 $\to$ 0.04 & $4{\times}4$--$7{\times}7$ & $9{\times}9$ \\
  HART-0.7B-1024 & 11.7\% / 3.1\%$^\dagger$ & 96/96 & 0.069 & 0.51 $\to$ 0.11 & $4{\times}4$--$12{\times}12$ & $16{\times}16$ \\
  Infinity-8B-1024 & 16.4\% / 1.5\% & 96/96 & 0.006 & 0.55 $\to$ 0.03 & $6{\times}6^\ddagger$ & $12{\times}12$ \\
  \midrule
  Infinity-2B (this paper) & 65--69\% / 7--8\% & \cref{sec:flip} & \cref{app:early} & 0.69 $\to$ 0.10 & $4{\times}4$--$16{\times}16$ & $20{\times}20$ \\
  \bottomrule
  \end{tabular}
  \caption{\textbf{The main findings in four further next-scale models.} Early mass / count: share of the two earliest visual scales in sink mass and count at the final step. Flip: prompts on which the $2{\times}2$ sinks stay closer to their original cell than to the mirror cell. V-only donor shift: projection of the prediction onto the donor direction when only the values of the $2{\times}2$ sink set are swapped with a background-blurred twin; all intervals exclude zero. New content: alignment of the whole-source donor-V swap of the $12{\times}12$ source with the donor's new content, at birth and at the final step. Last two columns: transformer grids at which the fixed final-step sink set gives a larger coarse reference projection than the rest of the source at equal direct write, and the first grid at which the rest leads or the two tie. $^\dagger$Among visual sinks; HART's 300 text-conditioning slots hold most of the sink mass, and its first cached visual grid is $2{\times}2$. $^\ddagger$Infinity-8B packs $2{\times}2$ VAE cells into one position, so its $6{\times}6$ source covers the $12{\times}12$ VAE grid; this entry rests on the native readout, the equal-write test was run at $12{\times}12$.}
  \label{tab:crossmodel}
\end{table*}

\Cref{sec:early,sec:aging} establish on Infinity-2B that early sinks are anchored to the grid and carry content, and that every cache turns from synthesis to reference, carried by the sinks on coarse grids. We repeated these measurements on STAR~\cite{ma2024star}, Switti~\cite{voronov2025switti}, HART~\cite{tang2025hart} (an autoregressive--diffusion hybrid) and Infinity-8B~\cite{han2025infinity}, four pretrained text-to-image models with different tokenizers, position encodings and conditioning (\cref{tab:crossmodel}). Each model runs at its native resolution and guidance on 96 prompts with two seeds and on 96 background-blur scenes, with sinks detected by \cref{eq:sink} on the keys it actually attends to. The fixed-set sweep covers every source from the first grid of at least $4{\times}4$ to the first of at least $24{\times}24$.

\paragraph{Early sinks: anchored and carrying content, in every model} In all four models the two earliest visual scales take 4--11 times as large a share of sink mass as of sink count, the count--mass separation of \cref{sec:where}. In STAR and Switti they also hold most of the sink mass, as in Infinity-2B. The other two models differ in what competes with them, not in the early sinks themselves. HART attends to 300 conditioning slots before the first image token, and their padding takes 84\% of all sink mass, so its early share is given among visual sinks. In Infinity-8B the early scales still hold 58\% of the sink mass at step 7; the current scale takes over only in the last steps. After a flip, the $2{\times}2$ sinks stay closer to their original cell on 96/96 prompts in every model. The V-only swap of the $2{\times}2$ sink set moves the prediction toward the donor in every model, with all four intervals above zero. The K-only swap moves it at most 7\% as far.

\paragraph{Where \cref{eq:mix} applies} The derivation of \cref{eq:mix} assumes that the four $2{\times}2$ cells enter attention as identical inputs (\cref{app:early}). In STAR, HART and Infinity-8B they already differ before RoPE, so either side of the attention can steer the anchor. Rewriting the query phase moves the $2{\times}2$ sink in a diagnostic head of STAR (192/192), Switti (159/192) and Infinity-8B (192/192); in HART the key phase moves it (192/192). The anchoring is common to all four models. In Infinity, whose four keys are identical before RoPE, only the query phase can steer it (\cref{tab:ruledout}).

\paragraph{Every cache turns away from new content} Swapped as a whole, every source of the sweep aligns with the donor's new content at 0.46--0.88 at birth and at 0.02--0.35 at the final step. At the final step the whole sources of STAR and Switti align with the coarse reference at 0.39--0.69, and the $12{\times}12$ source of Infinity-8B at 0.96. HART turns fastest: every source reaches 0.60--0.71 one step after birth. Its whole-source alignment then declines, and for $4{\times}4$--$9{\times}9$ the decline comes from the rest of the source, which turns against the reference at the final step ($-0.18$ to $-0.22$), while the sink sets stay positive (0.02--0.14).

\paragraph{The coarsest caches concentrate the reference in their sinks} At the final step, the fixed sink set of the coarsest sources moves the prediction further along the reference than an equal write by the rest of the same source in every model: STAR at $4{\times}4$ and $5{\times}5$ (95/96 prompts each), Switti from $4{\times}4$ to $7{\times}7$ (88--96/96) and HART from $4{\times}4$ to $12{\times}12$ (74--87/96 up to $9{\times}9$). In STAR and Switti these sinks also dominate natively: at $4{\times}4$ and $5{\times}5$ they deliver 65--80\% of the whole source's reference projection with 1.5--7.7\% of its slots. In Infinity-8B the fixed sinks of the $6{\times}6$ source hold 33\% of its attention with 2.2\% of its slots, rise from a reference alignment of $0.135$ at birth to $0.930$, and deliver 91\% of the whole-source projection.

\paragraph{The handover grid shifts between models; the pattern does not} In STAR, Switti and HART the sinks lead on every tested source up to a model-specific grid and on none beyond it; from the next grid on the rest of the source carries more of the reference or the two tie, as for $\src7$ and $\src8$ of Infinity-2B (\cref{app:equalwrite}). Infinity-8B, tested at two grids, shows the same order. The handover lies after $5{\times}5$ in STAR, after $7{\times}7$ in Switti, after $12{\times}12$ in HART, between $6{\times}6$ and $12{\times}12$ in Infinity-8B and after $16{\times}16$ in Infinity-2B. Within the Infinity family the shift is small when measured on the VAE grid: Infinity-8B hands over between $12{\times}12$ and $24{\times}24$ VAE cells, next to the $16{\times}16$--$20{\times}20$ of Infinity-2B, and its $6{\times}6$ source, which covers the same $12{\times}12$ VAE grid as $\src5$, reproduces the rise of $\src5$ in \cref{fig:aging}c. STAR and Switti, with their own tokenizers, hand over at coarser grids.

This shift accounts for the one main-text readout that no other model reproduces at the same transformer grid: the native rise of the fixed $12{\times}12$ set, which stays at or below 0.07 at the final step in all four models. In STAR, Switti and Infinity-8B the $12{\times}12$ source already lies past the handover; the sink-carried reference is present in these models, at coarser grids. In HART the $12{\times}12$ sinks still lead at equal write but gather only 8\% of the source's attention, so their native share of the reference is small (0.3\% of the whole-source projection). In Switti, whose sinks on grids of $16{\times}16$ and finer hold at most 1.1\% of the source's attention, the two sides tie there rather than reverse, and at $9{\times}9$ in STAR the difference is not resolved.

\paragraph{Matching} The realized writes of the two sides agree to within 2.0\% in every model.

\end{document}